\pdfoutput=1
\documentclass[10pt]{article} %
\usepackage[preprint]{tmlr}

\usepackage{amsmath,amsfonts,bm}

\def\eqref#1{equation~\ref{#1}}

\def\1{\bm{1}}

\DeclareMathAlphabet{\mathsfit}{\encodingdefault}{\sfdefault}{m}{sl}
\SetMathAlphabet{\mathsfit}{bold}{\encodingdefault}{\sfdefault}{bx}{n}

\newcommand{\E}{\mathbb{E}}

\newcommand{\softmax}{\mathrm{softmax}}

\newcommand{\Var}{\mathrm{Var}}

\usepackage[hidelinks]{hyperref}
\usepackage{url}
\usepackage{graphicx}
\usepackage{amsmath}
\usepackage{amssymb}
\usepackage{amsthm}
\usepackage{mathtools}
\usepackage{xcolor}
\usepackage{enumitem}
\usepackage{thmtools,thm-restate}

\newtheorem{theorem}{Theorem}

\newtheorem{citedtheorem}{Theorem}

\newtheorem{definition}[theorem]{Definition}
\theoremstyle{definition}
\newtheorem{assumption}[theorem]{Assumption}
\theoremstyle{plain}

\newcommand{\push}{\textup{PUSH}}
\newcommand{\pop}{\textup{POP}}
\newcommand{\noop}{\textup{NO-OP}}
\newcommand{\Prob}{\mathbb{P}}
\newcommand{\ind}{\mathbf{1}}
\newcommand{\Nat}{\mathbb{N}}
\newcommand{\Int}{\mathbb{Z}}
\newcommand{\Real}{\mathbb{R}}
\newcommand{\CKR}{C_{\mathrm{KR}}}
\newcommand{\tout}{t_{\mathrm{out}}}
\DeclareMathOperator{\Binom}{Binom}

\title{Length Generalisation Failure in Differentiable Stacks}

\author{\name Bence Kasz\'as \email bk654@bath.ac.uk \\
      \addr Department of Mathematical Sciences\\
      University of Bath
      \AND
      \name Sandipan Roy \email sr2081@bath.ac.uk \\
      \addr Department of Mathematical Sciences \\
      University of Bath
      \AND
      \name Michael Murray \email mjm253@bath.ac.uk\\
      \addr Department of Mathematical Sciences \\
      University of Bath}

\def\month{MM}  %
\def\year{YYYY} %
\def\openreview{\url{https://openreview.net/forum?id=XXXX}} %

\begin{document}

\maketitle

\begin{abstract}
Recurrent networks equipped with a differentiable stack are designed to learn algorithms that use a stack. It has been observed that the accuracy of these networks degrades on inputs longer than those seen in training and here we show that part of this failure comes from accumulated variance or uncertainty in the differentiable stack itself. Differentiable stacks store the expected state of a randomised discrete stack, in which one action is sampled at each step from the action distribution of the controller. Using this equivalence, we show that the probability of retrieving a token pushed $n$ steps prior is at most $2 \CKR/\sqrt{\mathcal{V}_n}$, where $\mathcal{V}_n$ is the total variance of the stack actions over these $n$ steps and $\CKR$ is the constant of the Kolmogorov-Rogozin inequality. For a controller with bounded action logits, which includes every such network with finite weights and bounded controller state, this probability is $\mathcal{O}(n^{-1/2})$ on every input. For binary sequence reversal with a constant action error $\epsilon$, we compute the retrieval probability exactly with a ballot-counting argument and bound it by $\eta/\sqrt{n\epsilon(1-\epsilon)}$ for a token output $2n$ steps after it is pushed, where $\eta \approx 0.4688$. We train StackRNNs with affine and MLP controllers on sequence reversal, Dyck-2 and stack manipulation. Beyond the training lengths, their accuracy decreases with the cumulative variance of the token to be output. For affine controllers it is the same function of $\mathcal{V}_n$ for all three tasks and at three stages of training, and the errors begin where the retrieval probability falls below $1/2$.
\end{abstract}

\section{Introduction}
\label{sec:intro} 

A model, trained on input sequences up to some bounded length, \emph{length-generalises} if it still computes the intended function on longer inputs. Classical approaches to generalisation in statistical learning theory do not address this, since a training distribution supported on short sequences gives no information about the behaviour of a model on longer ones. It is also a practical problem, as models that fit their training lengths often fail on inputs a small multiple of these lengths \citep{deletang2023neural, anil2022exploring, jelassi_length_2023}. Formal languages are a convenient setting in which to study this, since the target function is known exactly, and the type of automaton that generates a language (finite automaton, pushdown automaton or Turing machine) tells us what kind of memory a correct solution needs \citep{chomsky}.

A model can fail to length-generalise for two different reasons. It can learn a rule that agrees with the target only on the training lengths, or it can learn the right rule but be unable to store and retrieve information reliably over longer distances. Networks with an external memory address the second of these, by giving a recurrent network a memory with the structure that the task needs \citep{graves2014neural, joulin2015inferring, grefenstette2015learning}. A recurrent controller with a stack, which we call a StackRNN, can represent a pushdown automaton, and \citet{deletang2023neural} shows that adding a stack or a tape to a recurrent network improves length generalisation on the tasks that need this memory.

The stack in these models is differentiable. To train it with gradient descent, the discrete operations PUSH and POP are replaced by a combination of all possible operations, weighted by the probabilities that the controller assigns to them \citep{joulin2015inferring}. A controller with finite weights never assigns probability exactly one to an action, so at every step a small part of the contents of the stack is shifted in the wrong direction, and the stored symbols spread over neighbouring depths (Figure \ref{fig:stack-illustration}). This raises the question of whether the differentiable stack by itself limits the distance over which a stored token can be retrieved, even when the controller has learned the right actions. In this paper we answer this question for the differentiable stack of \citet{joulin2015inferring}, in the variant in which each pushed token is a distribution over a finite set of symbols.

Our analysis rests on the observation that the differentiable stack is the expected state of a discrete stack whose actions are sampled, one at each step, from the action distributions of the controller, which we formalise in Proposition \ref{prop:equivalence}. To follow individual tokens, we run a second stack under the same actions, which stores the time at which each token was pushed and so gives the probability that each token is at each depth (Section \ref{sec:derived}). The depth of a stored token in this randomised stack is a random walk with one step for each action, and the token is at the top of the stack only if the walk returns to its starting point. Anti-concentration inequalities for sums of independent random variables then bound the probability of this event in terms of the total variance of the actions. All proofs are in Appendix \ref{app:proofs}. Our contributions are the following.
\begin{enumerate}[leftmargin=*]
    \item We show that the probability of retrieving the token pushed $n$ steps earlier is at most $2\CKR/\sqrt{\mathcal{V}_n}$, where $\mathcal{V}_n$ is the total variance of the stack actions over these $n$ steps and $\CKR$ is the constant of the Kolmogorov-Rogozin inequality (Theorem \ref{thm:kr-bound}). For a controller with bounded action logits, which includes every StackRNN with finite weights and a bounded controller state, this probability is $\mathcal{O}(n^{-1/2})$ on every input (Corollary \ref{cor:finite-weights}). When the target symbol is uniform and independent of the actions and of the other pushed symbols, the probability that the correct symbol is at the top of the stack is at most that of random guessing plus a term of the same order (Theorem \ref{thm:random-guess}).
    \item For binary sequence reversal with a constant action error $\epsilon$, we compute the retrieval probability exactly with a ballot-counting argument, and bound it by $\eta/\sqrt{n\epsilon(1-\epsilon)}$ for a token output $2n$ steps after it is pushed, with $\eta \approx 0.4688$ (Proposition \ref{prop:reversal}).
    \item We train StackRNNs with affine and MLP controllers on sequence reversal, Dyck-2 and stack manipulation, with ten runs per configuration and checkpoints at fixed validation loss, and compute for every output token its cumulative variance and its exact retrieval probability. For the affine controllers, the fraction of correct predictions is the same function of $\mathcal{V}_n$ for all three tasks and validation losses, and the errors begin where the retrieval probability falls below $1/2$, at $\mathcal{V}_n \approx 3.4$, close to the value in the constant-error model. The MLP controllers make errors at smaller $\mathcal{V}_n$, and some of these errors are made on tokens that are retrieved with probability at least $1/2$ (Section \ref{sec:trained}).
\end{enumerate}

\section{Related Work}
\label{sec:related}

\paragraph{Differentiable stacks and neural memory.} External memory is added to neural networks to get around the fixed size of the state of a standard recurrent model. An early example is the Neural Turing Machine \citep{graves2014neural}, which reads from and writes to a memory matrix in a differentiable way, so that the whole model can be trained with gradient descent. For hierarchical data, later work used a differentiable stack instead. \citet{joulin2015inferring} extended recurrent networks with a stack whose PUSH and POP operations are replaced by continuous versions, mimicking a pushdown automaton, and \citet{grefenstette2015learning} used stacks and queues with unbounded capacity for transduction tasks. With a stack, networks can model context-free languages that need nested counting. \citet{suzgun2019memory} showed that recurrent networks with a differentiable stack learn generalised Dyck languages on the training lengths. They also tried making the stack actions closer to discrete during training, with a softmax temperature and with the Gumbel-Softmax estimator \citep{jang2017categoricalreparameterizationgumbelsoftmax}, and found that this did not improve performance in general. \citet{dusell-chiang-2020-learning} replaced the stack by a nondeterministic stack, which represents many stack configurations at once. Training these models is still difficult, and \citet{hao2018context} found that StackRNNs often use the stack as an unstructured buffer instead of learning the pushdown algorithm. These works design and train networks with a stack. We instead study the differentiable stack of \citet{joulin2015inferring} as a probabilistic object, and describe quantitatively how the uncertainty in the stack actions limits the distance over which a stored token can be retrieved.

\paragraph{Length generalisation in algorithmic tasks.} Length generalisation is a useful test of whether a model has learned the underlying algorithm or a heuristic that only works for the training lengths. In a large benchmark study, \citet{deletang2023neural} found that standard sequence models fail to length-generalise on many tasks from the Chomsky hierarchy, so minimising the training loss on short sequences does not guarantee generalisation to longer ones. This is not specific to recurrent models. The survey of \citet{strobl2024what} collects results showing that standard Transformers often cannot express algorithmic tasks independently of the input length. On arithmetic, \citet{jelassi_length_2023} found that Transformers generalise to longer additions only with relative position embeddings, and to longer multiplications only when a few long examples are added to the training set. Even Transformers with stack attention can fail to generalise to longer sequences \citep{dusell_stack_2024}. Most of this work is empirical, or concerns which functions a model class can express. Our emphasis is on a theoretical description of how length generalisation fails in a model that can express the target algorithm, and on identifying the quantity that controls the failure.

\paragraph{Length generalisation beyond neural memory.} Length generalisation has also been studied for sequence models without external memory. For recurrent networks, \citet{allenzhu2019can} show that SGD can learn a class of functions in which each output is a smooth two-layer network of earlier inputs, with time and sample complexity (almost) polynomial in the input length, whereas earlier generalisation bounds for recurrent networks grow exponentially with it. More recently, \citet{ruiz2025understanding} argue that recurrent models fail to length-generalise because training only exposes them to a limited set of states, and show that initialising the state with noise, or with the final state of another sequence, during a short phase of further training greatly improves length generalisation. For Transformers, \citet{yang_length_2026} ask whether one can compute a training length beyond which length generalisation is guaranteed. They show that no such computable bound exists for C-RASP, a class of languages closely linked to Transformers, already with two layers, while for fixed-precision Transformers a computable bound exists but is exponential. \citet{merrill2024illusion} show that, despite their recurrent form, state-space models cannot solve some simple state-tracking problems. In these models the information needed at a later step is stored in a recurrent state or recovered by attention. In a StackRNN it is stored in an external memory, and this lets us attribute the failure to a single quantity, the variance of the stack actions.

\section{Preliminaries}
\label{sec:prelim}

We use three stack models: the discrete stack of a pushdown automaton (Section \ref{sec:discrete}), its differentiable relaxation, which is the memory of the StackRNN (Sections \ref{sec:differentiable} and \ref{sec:stackrnn}), and the randomised discrete stack, a tool for analysis whose expected state is the differentiable stack (Section \ref{sec:derived}). 

For $n \in \Nat$ we write $\Delta^n \coloneqq \{x \in \Real^{n+1} : x_i \ge 0 \text{ for all } i,\ \sum_{i} x_i = 1\}$ for the probability simplex, whose elements we identify with probability distributions on a set with $n+1$ elements, and $[n] \coloneqq \{1,\dots,n\}$. We write $\mathbf{e}_s$ for the one-hot vector of an element $s$ of a finite set, and $\ind\{E\}$ for the indicator of an event $E$.

\subsection{Discrete Stack}
\label{sec:discrete}

A stack stores a sequence of symbols and can only be accessed through its top element. We fix a finite alphabet $\Gamma$, an empty symbol $\emptyset \notin \Gamma$, a depth $D \ge 2$ and the set of actions $\mathcal{A} \coloneqq \{\push, \pop, \noop\}$.

\begin{definition}[Discrete stack]
\label{def:discrete}
A discrete stack program of length $T$ is a sequence $((A_t, V_t))_{t=1}^T$ of actions $A_t \in \mathcal{A}$ and values $V_t \in \Gamma$. The discrete stack generated by it is the sequence of states $m(t) = (m_1(t), \dots, m_D(t)) \in (\Gamma \cup \{\emptyset\})^D$, $t \in \{0, \dots, T\}$, with $m_k(0) = \emptyset$ for all $k \in [D]$ and, for $t \in [T]$,
\begin{itemize}[leftmargin=*]
    \item if $A_t = \push$, then $m_1(t) = V_t$ and $m_k(t) = m_{k-1}(t-1)$ for $k \in \{2, \dots, D\}$;
    \item if $A_t = \pop$, then $m_k(t) = m_{k+1}(t-1)$ for $k \in [D-1]$ and $m_D(t) = \emptyset$;
    \item if $A_t = \noop$, then $m_k(t) = m_k(t-1)$ for $k \in [D]$.
\end{itemize}
Informally, \push{} moves every symbol down by one and puts $V_t$ on top, discarding the symbol at depth $D$, while \pop{} moves every symbol up by one, discarding the top. The value $V_t$ only matters when $A_t = \push$. We refer to $m_k(t)$ as the symbol at depth $k$ at time $t$, and $m_1(t)$ as the top of the stack at time $t$.
\end{definition}

\subsection{Differentiable Relaxation}
\label{sec:differentiable}

To train a network that uses a stack with gradient descent, \citet{joulin2015inferring} replace the discrete action by a probability distribution over the actions, and perform all three actions at once, weighted by their probabilities. We identify each symbol in $\Gamma \cup \{\emptyset\}$ with a standard basis vector of $\Real^{|\Gamma|+1}$, and index the rows of the differentiable stack by $k \in [D]$, so that row $k$ corresponds to depth $k$ of the discrete stack.

\begin{definition}[Differentiable stack]
\label{def:differentiable}
A differentiable stack program of length $T$ is a sequence $((\mathbf{a}_t, \mathbf{v}_t))_{t=1}^T$ of action distributions $\mathbf{a}_t = (a_t^{\push}, a_t^{\pop}, a_t^{\noop}) \in \Delta^2$ and value distributions $\mathbf{v}_t \in \Delta^{|\Gamma|}$ with $v_{t,\emptyset} = 0$. The differentiable stack generated by it is the sequence of matrices $S_0, \dots, S_T \in \Real^{D \times (|\Gamma|+1)}$, with rows $S_t[1], \dots, S_t[D]$, given by $S_0[k] = \mathbf{e}_\emptyset$ for $k \in [D]$ and, for $t \in [T]$,
\begin{equation*}
\begin{aligned}
S_t[1] &= a_t^{\push}\, \mathbf{v}_t + a_t^{\pop}\, S_{t-1}[2] + a_t^{\noop}\, S_{t-1}[1], \\
S_t[k] &= a_t^{\push}\, S_{t-1}[k-1] + a_t^{\pop}\, S_{t-1}[k+1] + a_t^{\noop}\, S_{t-1}[k], \qquad k \in \{2, \dots, D-1\}, \\
S_t[D] &= a_t^{\push}\, S_{t-1}[D-1] + a_t^{\pop}\, \mathbf{e}_\emptyset + a_t^{\noop}\, S_{t-1}[D].
\end{aligned}
\end{equation*}
We call $S_t[1]$ the top of the differentiable stack.
\end{definition} 

Each row $S_t[k]$ is a convex combination of elements of $\Delta^{|\Gamma|}$, so it lies in $\Delta^{|\Gamma|}$. If $\mathbf{a}_t$ and $\mathbf{v}_t$ are one-hot for every $t$, every row stays one-hot, and $S_t[k] = \mathbf{e}_{m_k(t)}$ for the discrete stack generated by the corresponding discrete program. For a general program the rows are mixtures, and Section \ref{sec:derived} shows that they are the distributions of the symbols of a randomised discrete stack.

\subsection{StackRNN}
\label{sec:stackrnn}

A StackRNN couples a recurrent controller with a differentiable stack \citep{joulin2015inferring}. Let $\Sigma$ be the input alphabet and $\Gamma$ the stack alphabet. The controller chooses among the $|\Gamma|+2$ actions $\mathcal{A}_\Gamma \coloneqq \{\push_\gamma : \gamma \in \Gamma\} \cup \{\pop, \noop\}$, where $\push_\gamma$ pushes $\gamma$, and has a state $\mathbf{q}_t \in \Real^{|Q|}$, indexed by a finite set $Q$, with a fixed initial state $\mathbf{q}_0$. At each time $t \in [T]$ it receives the vector
\begin{equation*}
\mathbf{z}_t = \begin{bmatrix} \mathbf{r}_t \\ \mathbf{x}_t \\ \mathbf{q}_{t-1} \end{bmatrix} \in \Real^{m}, \qquad m = (|\Gamma|+1) + |\Sigma| + |Q|,
\end{equation*}
where $\mathbf{r}_t = S_{t-1}[1] \in \Delta^{|\Gamma|}$ is the top of the stack and $\mathbf{x}_t \in \{0,1\}^{|\Sigma|}$ is the one-hot encoding of the current input token. It then computes
\begin{equation*}
\mathbf{q}_t = f_q(\mathbf{z}_t), \qquad \mathbf{a}_t =\softmax(\mathbf{g}_t),\ \text{ with } \ \mathbf{g}_t = f_a(\mathbf{z}_t),  \qquad \mathbf{o}_t =\softmax\big(f_o(\mathbf{z}_t)\big),
\end{equation*}
where $f_q$, $f_a$ and $f_o$ are maps with learned parameters, $\mathbf{g}_t \in \Real^{|\Gamma|+2}$ are the action logits, $\mathbf{a}_t$ is a distribution over $\mathcal{A}_\Gamma$, and $\mathbf{o}_t$ is the distribution over the next output token. The stack is updated as in Definition \ref{def:differentiable} with
\begin{equation*}
a_t^{\push} = \sum_{\gamma \in \Gamma} a_t^{\push_\gamma}, \qquad \mathbf{v}_t = \sum_{\gamma \in \Gamma} \frac{a_t^{\push_\gamma}}{a_t^{\push}}\, \mathbf{e}_\gamma,
\end{equation*}
which is well defined since every softmax probability is positive.
Conversely, every program of Definition \ref{def:differentiable} with $a_t^c > 0$ for all $c$ and $v_{t,\gamma} > 0$ for all $\gamma \in \Gamma$ arises in this way from $a_t^{\push_\gamma} = a_t^{\push} v_{t,\gamma}$, so the results below apply to both descriptions.

This form places no restriction on the architecture of the controller, and includes the controllers of \citet{joulin2015inferring} and \citet{suzgun2019memory}. Run on an input, a StackRNN produces a differentiable stack program $((\mathbf{a}_t, \mathbf{v}_t))_{t=1}^T$. The results of Sections \ref{sec:general} and \ref{sec:reversal} depend on the controller only through this program, and Corollary \ref{cor:finite-weights} uses in addition only a bound on the action logits $\mathbf{g}_t$.

\subsection{Discrete Stacks Derived from a Differentiable Stack}
\label{sec:derived}

Running a StackRNN on an input produces a differentiable stack program. We derive from it a discrete stack, the randomised discrete stack, which is used for analysis. It samples a discrete program from the differentiable program, which is kept fixed, and its expected state is the differentiable stack.

\begin{definition}[Randomised discrete stack]
\label{def:randomised}
Let $((\mathbf{a}_t, \mathbf{v}_t))_{t=1}^T$ be a differentiable stack program, and let $(A_1, V_1), \dots, (A_T, V_T)$ be independent random pairs with $\Prob(\{A_t = c\} \cap \{V_t = \gamma\}) = a_t^c\, v_{t,\gamma}$ for $c \in \mathcal{A}$ and $\gamma \in \Gamma$. The randomised discrete stack of the program is the random discrete stack $m(0), \dots, m(T)$ generated by $((A_t, V_t))_{t=1}^T$.
\end{definition}

The order of this construction matters, and the independence used in Section \ref{sec:general} rests on it. In a StackRNN the action distributions depend on each other, since $\mathbf{a}_t$ is computed from the top of the differentiable stack $S_{t-1}[1]$, which depends on $\mathbf{a}_1, \dots, \mathbf{a}_{t-1}$. Running the StackRNN on an input produces the whole program $((\mathbf{a}_t, \mathbf{v}_t))_{t=1}^T$ before any randomness is introduced, and only then do we sample one action from each $\mathbf{a}_t$. The distributions are fixed at this point, so we are free to choose how the samples depend on each other, and we sample them independently. The sampled stack is never read by the controller, so the randomised stack is open loop. %
Proposition \ref{prop:equivalence} shows that, with independent samples, the randomised stack reproduces the differentiable stack exactly. 

\begin{restatable}[Equivalence]{proposition}{propequivalence}
\label{prop:equivalence}
Let $S_0, \dots, S_T$ be the differentiable stack generated by a differentiable stack program, and $m(0), \dots, m(T)$ its randomised discrete stack, generated by the independent random pairs $(A_1, V_1),\dots (A_T, V_T)$ of Definition \ref{def:randomised}. Then for every $t \in \{0, \dots, T\}$, $k \in [D]$ and $\gamma \in \Gamma \cup \{\emptyset\}$,
\begin{equation*}
S_t[k]_\gamma = \Prob(m_k(t) = \gamma).
\end{equation*}
In other words, row $k$ of the differentiable stack is the distribution of the symbol at depth $k$ of the randomised discrete stack.
\end{restatable}

Proposition \ref{prop:equivalence} says that the differentiable stack only keeps the distribution of the symbol at each depth. It cannot tell which pushed token a symbol came from, and two tokens with the same symbol contribute to the same entry. To follow individual tokens, we run a second stack under the same actions, which stores the time at which each token was pushed instead of its symbol.

Given the random program of Definition \ref{def:randomised}, let $\ell(t) = (\ell_1(t), \dots, \ell_D(t)) \in ([T] \cup \{\emptyset\})^D$ be the discrete stack over the alphabet $[T]$ generated by the program $((A_t, t))_{t=1}^T$, that is, the stack that pushes the label $t$ at time $t$. We call $\ell$ the \emph{index stack}, and say that the token pushed at time $u$, or \emph{token $u$}, is at depth $k$ at time $t$ if $\ell_k(t) = u$. Since the labels are distinct, each token is at no more than one depth, and we write $\lambda(t,u) \coloneqq k$ if $\ell_k(t) = u$, and $\lambda(t,u) \coloneqq 0$ if token $u$ is not on the stack at time $t$.

Both stacks are generated with the same actions, so by induction on $t$ the symbol at each depth is the value of the token at that depth,
\begin{equation*}
m_k(t) = V_{\ell_k(t)} \qquad \text{for all } t \in \{0, \dots, T\} \text{ and } k \in [D],
\end{equation*}
where $V_\emptyset \coloneqq \emptyset$. The index stack also has the same law as the randomised discrete stack of the program $((\mathbf{a}_t, \mathbf{e}_t))_{t=1}^T$ over the alphabet $[T]$, whose values are the push times. By Proposition \ref{prop:equivalence}, applied to this program, $\Prob(\lambda(t,u) = k)$ is the mass that a differentiable stack storing push times instead of symbols, run with the same action distributions, puts on $u$ in row $k$. In particular, the probability that token $u$ is at the top at time $t$ is the mass that this stack puts on $u$ in its top row.

\section{Bounds on Exact-Token Retrieval}
\label{sec:general}

An algorithm that uses a stack pushes a token at one time and relies on retrieving that same token at a later time. A model can output the right symbol without retrieving this token, for instance when another token with the same symbol happens to be at the top of the stack, but it is then correct by chance. We therefore bound the probability of retrieving the exact token, which measures what the stack remembers. Section \ref{sec:reversal} relates it to the probability that the correct symbol is at the top.

\subsection{Retrieval Probability and Cumulative Variance}
\label{sec:retrieval}

Throughout this section we fix a differentiable stack program $((\mathbf{a}_t, \mathbf{v}_t))_{t=1}^T$, its randomised discrete stack $m$, and the index stack $\ell$ of Section \ref{sec:derived}.

\begin{definition}[Retrieval probability]
\label{def:retrieval}
Let $t_i < t \le T$ with $a_{t_i}^{\push} > 0$. The retrieval probability of the token pushed at time $t_i$, at time $t$, is
\begin{equation*}
p_{t_i}(t) \coloneqq \Prob\big(\lambda(t, t_i) = 1 \,\big|\, A_{t_i} = \push\big),
\end{equation*}
the probability that token $t_i$ is at the top of the stack at time $t$, given that it was pushed.
\end{definition}

Token $t_i$ is on the stack only if $A_{t_i} = \push$, so $\Prob(\lambda(t,t_i) = 1) = a_{t_i}^{\push}\, p_{t_i}(t)$. Since only one token is at the top at any time, the events $\{\lambda(t,u) = 1\}$, $u \in [t]$, are disjoint.

To bound $p_{t_i}(t)$, we follow the depth of token $t_i$. Let $n \coloneqq t - t_i$ and, for $s \in \{t_i+1, \dots, t\}$, let
\begin{equation*}
X_s \coloneqq \begin{cases}
    +1 & \text{if } A_s = \push, \\
    \phantom{+}0 & \text{if } A_s = \noop, \\
    -1 & \text{if } A_s = \pop.
\end{cases}
\end{equation*}
The $X_s$ are independent of each other and of $A_{t_i}$, since each $X_s$ is a function of $A_s$ alone and the actions of the randomised stack are sampled independently once the program is fixed (Section \ref{sec:derived}). Given $A_{t_i} = \push$, token $t_i$ is at depth $1$ at time $t_i$. At each later step it moves down by one on a PUSH, stays on a NO-OP and moves up by one on a POP, until it leaves the stack, either by a POP at depth $1$ or by a PUSH at depth $D$. While it is on the stack, its depth is therefore $\lambda(s, t_i) = 1 + \sum_{r=t_i+1}^{s} X_r$, and it is at the top at time $t$ exactly when this walk stays in $[D]$ up to time $t$ and ends at $1$. Writing $Z_n \coloneqq \sum_{s=t_i+1}^{t} X_s$ for the change in depth of the token if it is never removed, we get, on the event $\{A_{t_i} = \push\}$,
\begin{equation*}
\{\lambda(t, t_i) = 1\} = \Big\{1 + \sum_{r=t_i+1}^{s} X_r \in [D] \text{ for all } s \in \{t_i+1, \dots, t\}\Big\} \cap \{Z_n = 0\} \subseteq \{Z_n = 0\}.
\end{equation*}
Let $\sigma_s^2 \coloneqq \Var(X_s)$, note $\sigma_s^2$ is zero if and only if a single action has probability one at step $s$. %
We define the \emph{cumulative variance} as
\begin{equation*}
\mathcal{V}_n \coloneqq \sum_{s=t_i+1}^{t} \sigma_s^2.
\end{equation*}
The cumulative variance $\mathcal{V}_n$ measures the uncertainty in the stack actions between the push of the token and time $t$. It is zero exactly when every action in this interval is deterministic, and it grows with every step at which the controller is uncertain about its action. In the next section we bound the retrieval probability in terms of cumulative variance, using the Kolmogorov-Rogozin inequality \citep{rogozin_estimate_1961}.

\subsection{Upper Bounds via the Kolmogorov-Rogozin Inequality}
\label{sec:kr}

\begin{restatable}[Decay of the retrieval probability]{theorem}{thmkr}
\label{thm:kr-bound}
Let $t_i < t \le T$ with $a_{t_i}^{\push} > 0$, let $n = t - t_i$, and suppose that $\mathcal{V}_n > 0$. Then
\begin{equation*}
p_{t_i}(t) \le \sup_{k \in \Int} \Prob(Z_n = k) \le \frac{2\CKR}{\sqrt{\mathcal{V}_n}},
\end{equation*}
where $Z_n = \sum_{s=t_i+1}^{t} X_s$ is the change in depth of token $t_i$ if it is never removed, with the steps $X_s$ of Section \ref{sec:retrieval}, and $\CKR$ is the absolute constant of the Kolmogorov-Rogozin inequality (Theorem \ref{lem:kr}). In particular, if $\sigma_s^2 \ge \sigma_{\min}^2 > 0$ for every $s \in \{t_i+1, \dots, t\}$, then $p_{t_i}(t) \le 2\CKR/(\sigma_{\min}\sqrt{n})$.
\end{restatable}

Theorem \ref{thm:kr-bound} says that the uncertainty, or variance in actions, accumulated between the push of a token and its target retrieval time, limits whether the token can be retrieved. This is true regardless of the task, the other tokens or whether the most likely actions are correct. Heuristically, the depth of the token after $n$ steps is spread over an interval of width of order $\sqrt{\mathcal{V}_n}$. Furthermore, for a StackRNN the variances are bounded away from zero automatically, since the action distribution is a softmax of logits, which are bounded when the weights are fixed and the controller state stays bounded.

\begin{restatable}[Bounded action logits]{corollary}{corfinite}
\label{cor:finite-weights}
Suppose that $\mathbf{a}_t = \softmax(\mathbf{g}_t)$ for logits $\mathbf{g}_t \in \Real^K$ over a set of $K \ge 2$ actions, each of which acts on the stack as a PUSH, a POP or a NO-OP, with at least one PUSH and at least one POP, as for $\mathcal{A}_\Gamma$ with $K = |\Gamma|+2$. If $|g_t^c| \le M$ for every $t \in [T]$ and every action $c$, then for every $t_i \in [T]$ and $n \ge 1$ with $t_i + n \le T$,
\begin{equation*}
p_{t_i}(t_i + n) \le \CKR \sqrt{\frac{1 + (K-1)e^{2M}}{n}}.
\end{equation*}
\end{restatable}

The bound tends to zero as $n \to \infty$ for every fixed $M$, so exact retrieval over unbounded distances needs action logits that are unbounded along the run. The logits are bounded whenever they are a continuous function of variables that stay in a compact set. This holds for the sigmoid, tanh and LSTM controllers of \citet{joulin2015inferring} and \citet{suzgun2019memory}, whose logits are affine functions of a hidden state with coordinates in $[-1,1]$, and for the controllers of Section \ref{sec:setup}, whose logits are affine functions of bounded vectors, so these controllers need unbounded weights to retrieve tokens over unbounded distances. A controller whose state can grow without bound, such as a recurrent network with ReLU activations that counts, can have unbounded logits with fixed weights.

\section{Sequence Reversal with a Constant Action Error}
\label{sec:reversal}

Theorem \ref{thm:kr-bound} holds for any action distributions, but leaves the constant $\CKR$ unspecified. We now compute the retrieval probability exactly in a model of sequence reversal with a constant action error, and relate it to the probability that the correct symbol is at the top of the stack. In sequence reversal the model has to output every input symbol, so it has to retrieve every token it pushed, each exactly once.

The input is a sequence $\xi_1, \dots, \xi_\tau \in \Gamma$, read by a StackRNN as $\mathbf{x}_t = \mathbf{e}_{\xi_t}$, and the target output is $\xi_\tau, \dots, \xi_1$. A controller that implements the stack algorithm pushes $\xi_t$ at every step $t \le \tau$ and pops at every step $t > \tau$. We call these the pushing phase and the popping phase. The token pushed at time $t_i$ is then at depth $\tau - t_i + 1$ at time $\tau$, and at the top at time $\tout \coloneqq 2\tau - t_i$, from where it is output. We write $n \coloneqq \tau - t_i$, so that $\tout = \tau + n$ and the token spends $n$ steps in each phase. The model of Section \ref{sec:prelim} also has the action NO-OP, which the stack algorithm needs only once the stack is empty. To obtain a model that can be solved exactly, we make two simplifying assumptions, which Theorem \ref{thm:kr-bound} does not need: the controller never takes NO-OP, and at every step it takes the correct action for its phase with the same probability $1-\epsilon$, whatever the input.

\begin{assumption}[Constant action error]
\label{ass:constant}
Let $\epsilon \in (0, \tfrac12)$, $D \ge \tau$ and $T = 2\tau$. The actions $A_1, \dots, A_{T}$ are independent of each other and of the values, and take values in $\{\push, \pop\}$, with $\Prob(A_t = \push) = 1 - \epsilon$ for $t \le \tau$ and $\Prob(A_t = \pop) = 1 - \epsilon$ for $t > \tau$, and $V_t = \xi_t$ for $t \le \tau$.
\end{assumption}

Under Assumption \ref{ass:constant}, every $X_s$ takes the values $\pm 1$ and has variance $\sigma_s^2 = 4\epsilon(1-\epsilon)$. There are $2n$ steps between the push of token $t_i$ and time $\tout$, so $\mathcal{V}_{2n} = 8n\epsilon(1-\epsilon)$, and Theorem \ref{thm:kr-bound} applies directly and gives $p_{t_i}(\tout) \le \CKR/\sqrt{2n\epsilon(1-\epsilon)}$. Here the depth of the token is a simple random walk, whose paths we can count, and this gives the retrieval probability exactly, together with a bound of the same order with the explicit constant $\eta \approx 0.4688$ in place of $\CKR$ (Proposition \ref{prop:reversal}).

\begin{restatable}[Ballot counting, \citealp{feller1968introduction}, Chapter III]{lemma}{lemballot}
\label{lem:ballot}
For $n \ge 0$ and $k \ge 1$, let $N_{1 \to k, n}$ be the number of paths $(s_0, \dots, s_n) \in \Int^{n+1}$ with $s_0 = 1$, $s_n = k$, $|s_j - s_{j-1}| = 1$ for $j \in [n]$, and $s_j \ge 1$ for all $j$. Then
\begin{equation*}
N_{1 \to k, n} = \binom{n}{\frac{n+k-1}{2}} - \binom{n}{\frac{n+k+1}{2}}
\end{equation*}
if $n + k - 1$ is even, and $N_{1 \to k, n} = 0$ otherwise, where $\binom{n}{j} \coloneqq 0$ for $j > n$. The number $N_{k \to 1, n}$ of such paths from $k$ to $1$ is the same.
\end{restatable}

Under Assumption \ref{ass:constant}, the paths in Lemma \ref{lem:ballot} are the possible trajectories of the depth of the token: it starts at depth $1$ when it is pushed onto the stack, moves up or down by one at each step, and stays on the stack, that is, at depth at least $1$. Without the last constraint, a path of $n$ steps from $1$ to $k$ has $\frac{n+k-1}{2}$ upward steps, so there are $\binom{n}{(n+k-1)/2}$ such paths. The paths that reach depth $0$ are removed with the reflection principle. We count the number of these "bad" paths by using the fact that reflecting such a path about $0$ up to its first visit to $0$ gives a path from $-1$ to $k$, and this is a bijection onto all paths from $-1$ to $k$, of which there are $\binom{n}{(n+k+1)/2}$. Reading a path backwards gives the same count for paths from $k$ to $1$. The full proof is in Appendix \ref{app:proofs}.

\begin{restatable}[Exact retrieval in sequence reversal]{proposition}{propreversal}
\label{prop:reversal}
Suppose that Assumption \ref{ass:constant} holds, let $t_i \in [\tau - 1]$, $n \coloneqq \tau - t_i$ and $\tout \coloneqq \tau + n$. For $k \ge 1$ let
\begin{equation*}
P_n(k) \coloneqq N_{1 \to k, n}\, (1-\epsilon)^{\frac{n+k-1}{2}}\, \epsilon^{\frac{n-k+1}{2}}
\end{equation*}
if $n + k - 1$ is even, and $P_n(k) \coloneqq 0$ otherwise. Then the following hold.
\begin{enumerate}[label=(\roman*)]
    \item $\Prob\big(\lambda(\tau, t_i) = k \,\big|\, A_{t_i} = \push\big) = P_n(k)$ for every $k \ge 1$.
    \item $\Prob\big(\lambda(\tout, t_i) = 1 \,\big|\, \{\lambda(\tau, t_i) = k\} \cap \{A_{t_i} = \push\}\big) = P_n(k)$ for every $k \ge 1$ with $P_n(k) > 0$.
    \item The retrieval probability satisfies
    \begin{equation*}
    p_{t_i}(\tout) = \sum_{k=1}^{n+1} P_n(k)^2 \le \frac{\eta}{\sqrt{n\epsilon(1-\epsilon)}},
    \end{equation*}
    where $\eta \approx 0.4688$ is the constant of Theorem \ref{lem:bcv}, due to \citet{baillon2016sharp}.
\end{enumerate}
\end{restatable}

Part (i) is the distribution of the depth of the token at the end of the pushing phase, and part (ii) is the probability that the token returns to the top from depth $k$ during the popping phase. The two are equal because a path from depth $1$ to depth $k$ in the pushing phase, read backwards, is a path from depth $k$ to depth $1$ in the popping phase, with PUSH and POP exchanged, so that every correct step stays correct. The bound in (iii) has the same order as the bound of Theorem \ref{thm:kr-bound}, with an explicit constant. It uses that the retrieval probability is a sum of squares of probabilities, each of which is at most the largest probability of a binomial distribution.

Proposition \ref{prop:reversal} concerns the exact token, but the output of a model is a symbol. The probability that the correct symbol is at the top of the stack also counts other tokens with the same symbol, and so it depends on how the symbols are distributed. The index stack, the identity $m_k(t) = V_{\ell_k(t)}$ and Definition \ref{def:retrieval} only use the actions, so they apply to a discrete stack generated by any random program $((A_s, V_s))_{s=1}^T$, not only to a randomised stack, with the condition $a_{t_i}^{\push} > 0$ replaced by $\Prob(A_{t_i} = \push) > 0$. To compare the probability of the correct symbol with random guessing, we make the following assumption, under which any token other than the target matches the target symbol with probability $1/|\Gamma|$. The input symbols of our experiments are independent and uniformly distributed, but the assumption also requires independence from the actions, and it fails for most sequence distributions of interest.
 
\begin{assumption}[Target symbol]
\label{ass:symbol}
For fixed $t_i < t \le T$, the value $V_{t_i}$ is uniformly distributed on $\Gamma$ and independent of the collection $(A_1, \dots, A_T, (V_s)_{s \in [t] \setminus \{t_i\}})$.
\end{assumption}

Values pushed after time $t$ do not affect $m(t)$, so they are not constrained. Assumption \ref{ass:symbol} holds, for example, under Assumption \ref{ass:constant} when the input symbols are independent and uniformly distributed and every symbol pushed by mistake during the output is independent of $\xi_{t_i}$. It does not hold for a trained controller, whose actions depend on the symbols it reads (Section \ref{sec:conclusion}). The following result does not use the constant action error, and holds for any random program.

\begin{restatable}[Symbol match and random guessing]{theorem}{thmrandom}
\label{thm:random-guess}
Let $m$ be the discrete stack generated by a random program $((A_s, V_s))_{s=1}^T$, let $t_i < t \le T$ with $\Prob(A_{t_i} = \push) > 0$, and suppose that Assumption \ref{ass:symbol} holds for $t_i$ and $t$. Let
\begin{equation*}
\pi_{t_i}(t) \coloneqq \Prob\big(m_1(t) = V_{t_i} \,\big|\, A_{t_i} = \push\big), \qquad e_{t_i}(t) \coloneqq \Prob\big(m_1(t) = \emptyset \,\big|\, A_{t_i} = \push\big).
\end{equation*}
Then the following hold.
\begin{enumerate}[label=(\roman*)]
    \item $\displaystyle \pi_{t_i}(t) = \frac{1}{|\Gamma|} + \Big(1 - \frac{1}{|\Gamma|}\Big) p_{t_i}(t) - \frac{e_{t_i}(t)}{|\Gamma|}$.
    \item $\displaystyle \Prob\big(m_1(t) = V_{t_i}\big) \le \frac{1}{|\Gamma|} + \Big(1 - \frac{1}{|\Gamma|}\Big) \Prob(A_{t_i} = \push)\, p_{t_i}(t)$.
\end{enumerate}
If moreover the actions $A_1, \dots, A_T$ are independent and $\mathcal{V}_n > 0$, where $n = t - t_i$, then $\pi_{t_i}(t)$ and $\Prob(m_1(t) = V_{t_i})$ are both at most $\frac{1}{|\Gamma|} + \big(1 - \frac{1}{|\Gamma|}\big)\frac{2\CKR}{\sqrt{\mathcal{V}_n}}$.
\end{restatable}

Part (ii) relates to the differentiable stack. Suppose that the action distributions are fixed and the values are the symbols of a random input $\xi$, pushed with $\mathbf{v}_s = \mathbf{e}_{\xi_s}$, where $\xi_{t_i}$ is uniform on $\Gamma$ and independent of the other symbols, so that Assumption \ref{ass:symbol} holds. Applying Proposition \ref{prop:equivalence} for each fixed input and averaging over $\xi$ gives $\Prob(m_1(t) = \xi_{t_i}) = \E\big[S_t[1]_{\xi_{t_i}}\big]$, the expected mass that the differentiable stack puts on the target symbol at the top. If the action logits are bounded by $M$, Theorem \ref{thm:random-guess}(ii) and Corollary \ref{cor:finite-weights} give
\begin{equation*}
\E\big[S_{t_i+n}[1]_{\xi_{t_i}}\big] \le \frac{1}{|\Gamma|} + \Big(1 - \frac{1}{|\Gamma|}\Big) \CKR \sqrt{\frac{1 + (K-1)e^{2M}}{n}},
\end{equation*}
which tends to $1/|\Gamma|$ as $n \to \infty$.

By Theorem \ref{thm:random-guess}(i), $\pi_{t_i}(t) < 1/|\Gamma|$ if and only if $e_{t_i}(t) > (|\Gamma| - 1)\, p_{t_i}(t)$. If the top of the stack is never empty, the symbol match probability is therefore at least $1/|\Gamma|$ for every value of the retrieval probability, and it can only fall below random guessing when the stack is empty with positive probability.

\begin{figure}[t]
    \centering
    \includegraphics[width=0.75\linewidth]{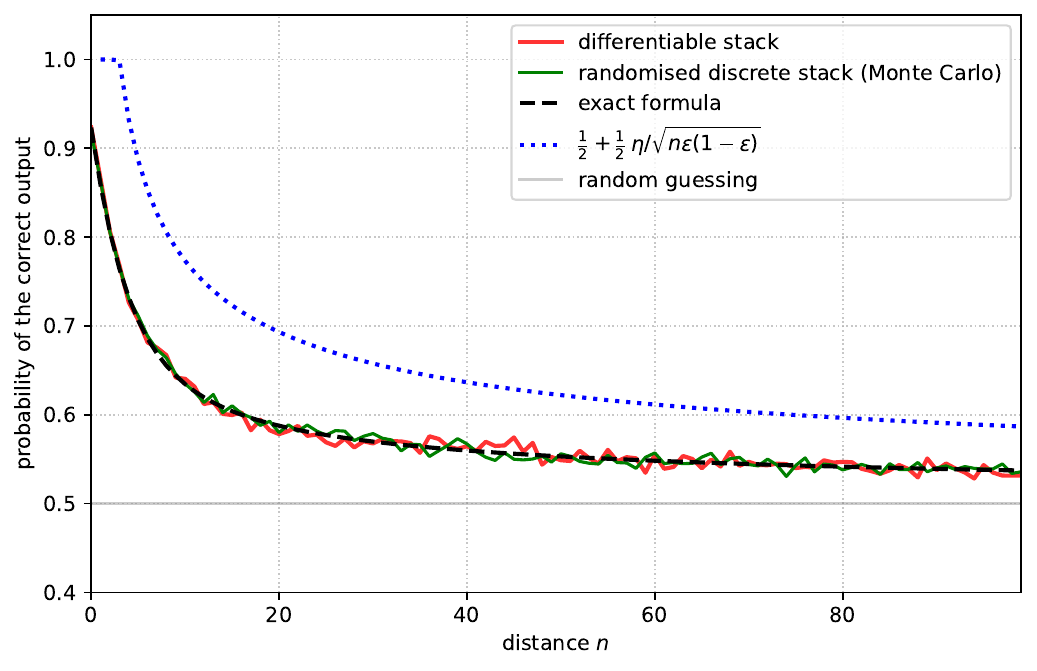}
    \caption{Probability of the correct output against the distance $n$, for sequence reversal with $|\Gamma| = 2$, $\tau = 100$ and $\epsilon = 0.08$, with the output rule of Corollary \ref{cor:output}. Red: differentiable stack, averaged over $500$ random inputs. Green: randomised discrete stack, Monte Carlo with $8000$ samples. Black: the exact value of Corollary \ref{cor:output}. Dotted blue: the bound $\frac12 + \frac12\,\eta/\sqrt{n\epsilon(1-\epsilon)}$ from Proposition \ref{prop:reversal}(iii).}
    \label{fig:theory-vs-empirical}
\end{figure}

To check these results numerically, we compare the probability of the correct output under the differentiable stack, under the randomised discrete stack, and from the exact formula, for a binary alphabet, $\tau = 100$, $\epsilon = 0.08$ and $D > 2\tau$ (Figure \ref{fig:theory-vs-empirical}). In these simulations the output at time $\tout + 1$, the step that should return token $t_i$, is the symbol popped at that step, and a uniformly random symbol if the controller pushes instead or the stack is empty. A symbol pushed by mistake during the output is the symbol of a token pushed after token $t_i$, so it is independent of $\xi_{t_i}$. For this output rule, the probability of the correct output has the following exact form.

\begin{restatable}[Output of the popped symbol]{corollary}{coroutput}
\label{cor:output}
Suppose that Assumption \ref{ass:constant} holds, let $t_i \in [\tau-1]$, and let $n$ and $\tout$ be as in Proposition \ref{prop:reversal}. Suppose that Assumption \ref{ass:symbol} holds for $t_i$ and $\tout$, and let $G$ be uniformly distributed on $\Gamma$ and independent of all actions and values. Let $O \coloneqq m_1(\tout)$ if $A_{\tout+1} = \pop$ and $m_1(\tout) \neq \emptyset$, and $O \coloneqq G$ otherwise. Then
\begin{equation*}
\Prob\big(O = \xi_{t_i}\big) = \frac{1}{|\Gamma|} + \Big(1 - \frac{1}{|\Gamma|}\Big)(1-\epsilon)^2\, p_{t_i}(\tout).
\end{equation*}
\end{restatable}

In Figure \ref{fig:theory-vs-empirical}, the red curve uses the differentiable stack with the same output rule, with the popped mass $(1-\epsilon)\,S_{\tout}[1]$ in place of the popped symbol and the remaining probability, including the mass on $\emptyset$, spread uniformly over $\Gamma$. The green curve estimates the same probability with the randomised discrete stack, and the black curve is the exact value of Corollary \ref{cor:output}. By Proposition \ref{prop:equivalence}, applied for each input, the red curve equals the black curve in expectation over the input, and so does the green curve. The largest difference between the curves is $0.02$, which comes from the finite number of samples. All three decrease with $n$ towards $1/|\Gamma| = 0.5$, below the bound of Proposition \ref{prop:reversal}(iii).

\section{Length Generalisation in Trained Models}
\label{sec:trained}

The bounds of Section \ref{sec:general} hold for any sequence of action distributions, but a trained model changes its action distributions from step to step, and its output is a symbol predicted from the top of the stack. We therefore ask two questions of trained StackRNNs with different controllers. Does their accuracy beyond the training lengths depend on the input mainly through $\mathcal{V}_n$? And do their errors begin where the retrieval probability falls below $1/2$?

\begin{figure}[t]
    \centering
    \includegraphics[width=0.95\linewidth]{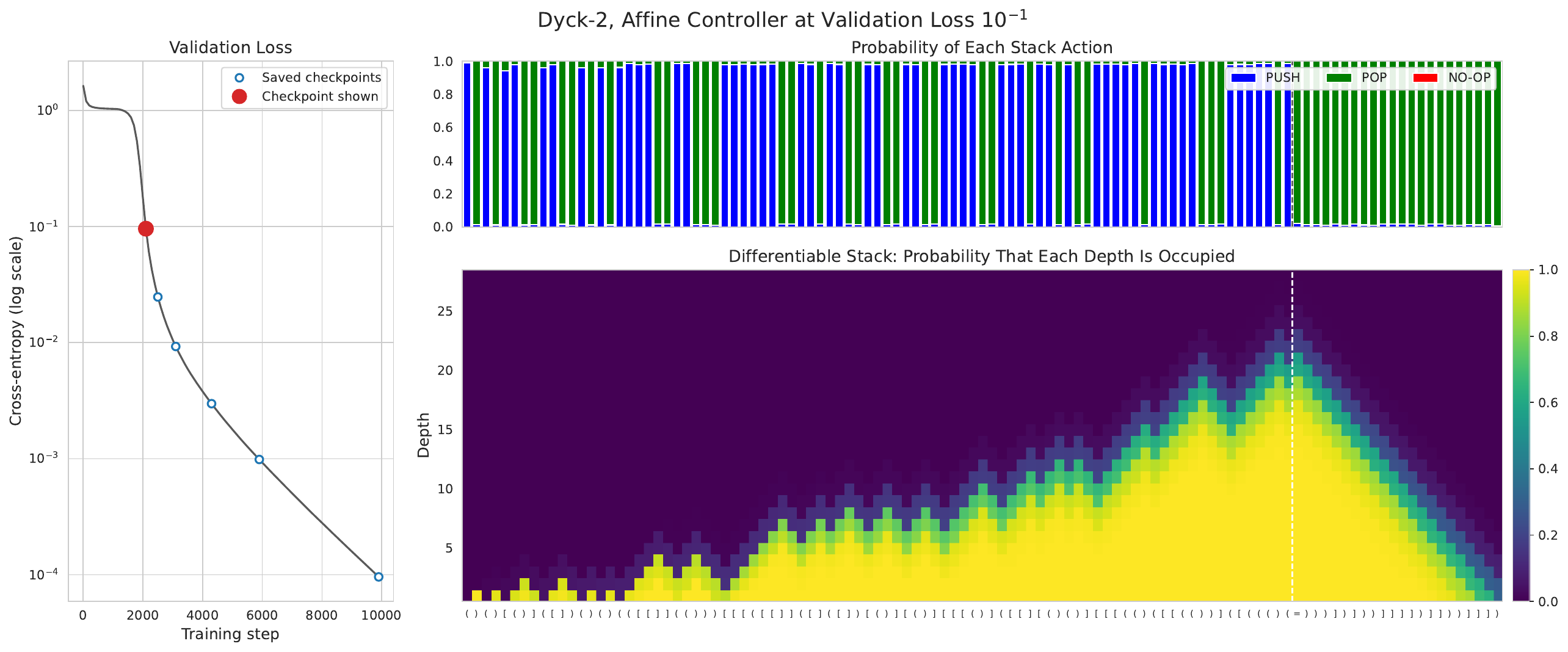}
    \caption{An affine controller on Dyck-2 at the first validation step with loss below $10^{-1}$ (step $2{,}100$). Left: validation loss, with the saved checkpoints. Right: the action probabilities (top) and the probability that each depth of the differentiable stack is occupied, $1 - S_t[k]_\emptyset$ (bottom), on an input of length $87$ with the correct output fed back. The dashed line marks EQ. The controller rarely takes a wrong action, but the occupied depths spread as the input gets longer. The only wrong prediction is the $16$th closing bracket, whose token has $\mathcal{V}_n = 4.3$.}
    \label{fig:stack-illustration}
\end{figure}

\begin{figure}[t]
    \centering
    \includegraphics[width=0.85\linewidth]{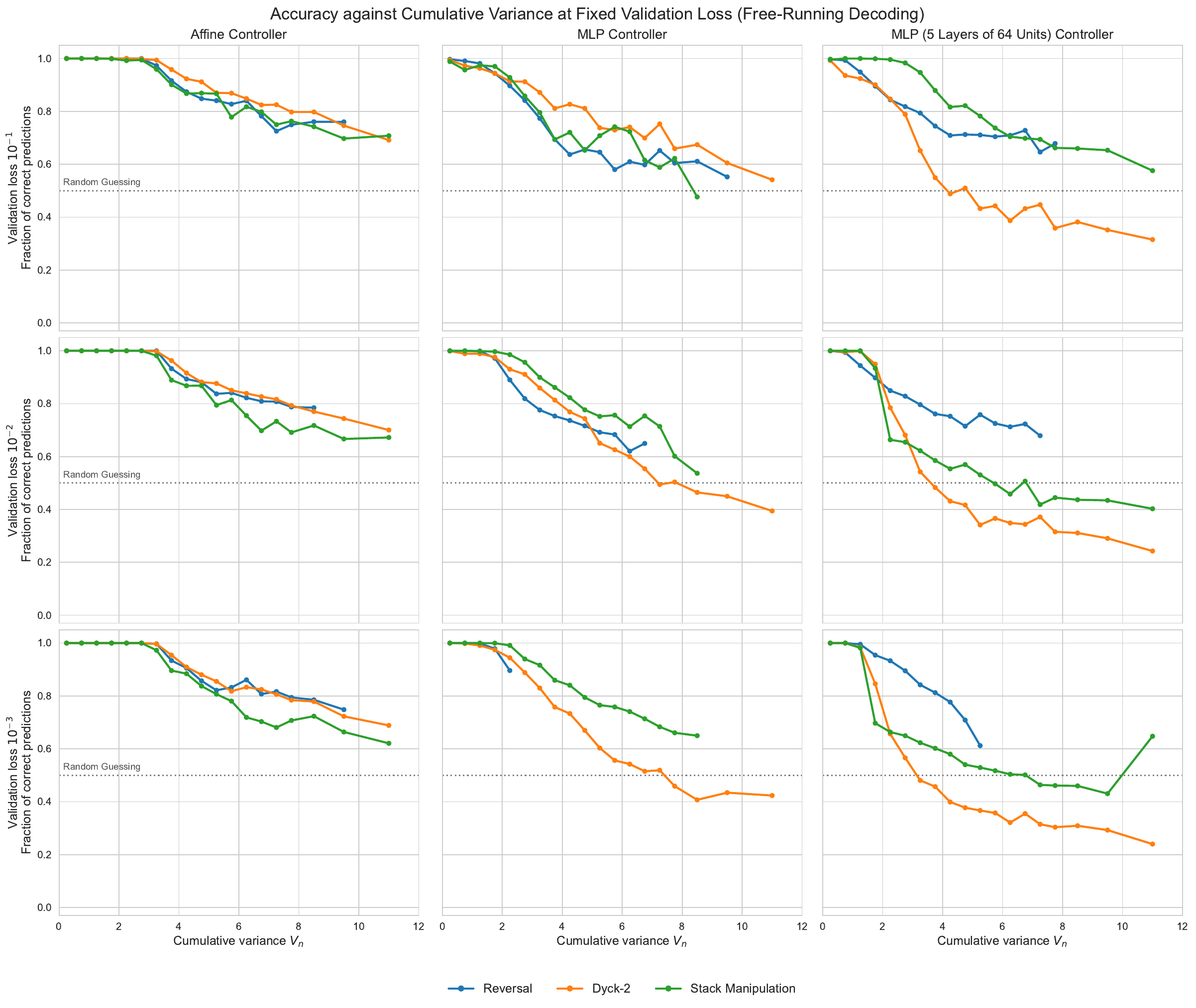}
    \caption{Fraction of correct predictions against the cumulative variance $\mathcal{V}_n$ of the token that should be output, with free-running decoding. Rows: checkpoints at validation loss $10^{-1}$, $10^{-2}$ and $10^{-3}$. Columns: controllers. Curves: tasks, each the mean over runs of the fraction correct in bins of $\mathcal{V}_n$, for the tokens that pass the filter (Appendix \ref{app:experiments}). Dotted: random guessing.}
    \label{fig:accuracy-grid}
\end{figure}

\paragraph{Setup.}
\label{sec:setup}
We use three tasks: reversing a binary string, completing a prefix of a Dyck word over two bracket types with its closing brackets (Dyck-2), and stack manipulation \citep{deletang2023neural}, in which the input is the initial content of a stack followed by the instructions POP, PUSH 0 and PUSH 1, and the output is the final stack from top to bottom. The output follows the delimiter EQ and ends with EOS. Each task is solved by a pushdown automaton, whose stack actions we call the reference actions. We compare three controllers: an affine controller with a softmax state, an MLP with one hidden layer of width $64$ and a $\tanh$ state, and a deep MLP with five such layers (Appendix \ref{app:experiments}). For fixed weights all three have bounded action logits, so Corollary \ref{cor:finite-weights} applies. We train ten runs per task and controller with Adam on inputs of length at most $L_{\mathrm{train}} = 60$, and save the parameters the first time the validation loss falls below $10^{-1}$, $10^{-2}$ and $10^{-3}$, so that the models we compare fit the training distribution about equally well.

\paragraph{Evaluation.}
The model reads the input and then decodes greedily, feeding its own predictions back; its output ends at the first EOS, and every later target token counts as wrong. For each output token, the reference actions give the times $t_i$ and $t+1$ at which it is pushed and popped, so the prediction at time $t+1$, which reads $\mathbf{r}_{t+1} = S_t[1]$, should be its symbol. We record whether it is, the cumulative variance $\mathcal{V}_n$ of the model's action distributions over the $n = t - t_i$ steps in between, and, for $\mathcal{V}_n \le 12$, the exact retrieval probability $p_{t_i}(t)$ (Appendix \ref{app:experiments}). For each checkpoint we choose input lengths at which $\mathcal{V}_n$ reaches about $10$. Since these quantities use the times of the reference, we keep a token only if the most likely effect of each action (PUSH, POP or NO-OP) agrees with the reference from its push to its pop. This filter mainly removes runs that use the stack differently, such as an affine run on sequence reversal that reads every token one step late.

\paragraph{Retrieval and the top of the stack.}
Let $\gamma \in \Gamma$. By Proposition \ref{prop:equivalence}, $S_t[1]_\gamma = \Prob(m_1(t) = \gamma)$, and $m_1(t) = V_{t_i}$ on the event $\{\lambda(t, t_i) = 1\}$, which depends only on the actions. Since $V_{t_i}$ is independent of the actions, $S_t[1]_\gamma \ge \Prob(\{\lambda(t, t_i) = 1\} \cap \{V_{t_i} = \gamma\}) = a_{t_i}^{\push} v_{t_i,\gamma}\, p_{t_i}(t)$. If this exceeds $1/2$, more than half of the mass at the top of the stack is on $\gamma$, whatever the symbols of the other tokens. When the controller pushes $\gamma$ with probability close to one, this threshold is close to $p_{t_i}(t) = 1/2$.

\paragraph{Results.}
For the affine controller, the fraction of correct predictions is the same function of $\mathcal{V}_n$ for all three tasks and validation losses (Figure \ref{fig:accuracy-grid}, left). It is $1$ up to $\mathcal{V}_n \approx 3$ and falls to about $0.7$ at $\mathcal{V}_n = 10$. Training to a lower validation loss leaves this curve unchanged. It only slows the growth of $\mathcal{V}_n$ with the input length, by a factor of about six on Dyck-2 between $10^{-1}$ and $10^{-3}$, and so moves the failure to longer inputs.

These errors begin where the retrieval probability falls below $1/2$. Of the $19{,}539$ wrong predictions of the affine controllers with $\mathcal{V}_n \le 12$, only $30$ are made on tokens with $p_{t_i}(t) \ge 1/2$. The retrieval probability crosses $1/2$ at $\mathcal{V}_n$ between $3.1$ and $3.4$, depending on the task, close to the value in the constant-error model of Section \ref{sec:reversal}. Beyond this point the target is no longer guaranteed the majority at the top of the stack, and a prediction is correct when the other tokens near the top share its symbol, so the accuracy decreases slowly towards $1/2$, as Theorem \ref{thm:random-guess} describes for the randomised stack.

The MLP controllers make errors at smaller $\mathcal{V}_n$, and their curves differ more between tasks. Part of their errors is not explained by retrieval: $15\%$ of the wrong predictions of the MLP and $24\%$ of those of the deep MLP are made on tokens with $p_{t_i}(t) \ge 1/2$, and our bounds do not describe them. On Dyck-2 and stack manipulation some of their curves fall below $1/2$. For the MLP on Dyck-2 and the deep MLP on both tasks, this comes mostly from an early EOS, which ends the output. With the correct output fed back, the curves stay above $1/2$ up to $\mathcal{V}_n = 10$ (Appendix \ref{app:experiments}).

\section{Summary, Limitations and Future Work}
\label{sec:conclusion}

We showed that the differentiable stack limits the distance over which a stored token can be retrieved, even when the most likely actions of the controller are correct. Since the differentiable stack is the expected state of a randomised discrete stack, the probability of retrieving a token pushed $n$ steps earlier is at most $2\CKR/\sqrt{\mathcal{V}_n}$, and so of order $n^{-1/2}$ for any controller with bounded action logits. Exact retrieval over unbounded distances therefore needs action logits that grow without bound along the run, and so, for a controller with a bounded state, unbounded weights. In trained StackRNNs, the accuracy beyond the training lengths decreases with the cumulative variance of the token that is output. For affine controllers it is the same function of $\mathcal{V}_n$ for all three tasks and validation losses, and the errors begin where the retrieval probability falls below $1/2$. MLP controllers make errors at smaller $\mathcal{V}_n$, some of them on tokens that are retrieved with probability at least $1/2$, so for these controllers the stack is not the only cause of failure.

Our bounds concern the retrieval of a token, not the accuracy of the output. Theorem \ref{thm:random-guess} relates the two only when the target symbol is uniform and independent of the actions and of the other pushed symbols (Assumption \ref{ass:symbol}), which fails for a trained controller, and bounding the output accuracy of a trained StackRNN directly remains open. The analysis also takes the action distributions as given. Proposition \ref{prop:equivalence} does not describe a discrete stack whose contents are fed back into the controller, and we have not analysed the recurrent state of the controller, which must retain information such as the phase of sequence reversal. In our experiments the deep MLP sometimes ends its output while the stack still holds tokens (Appendix \ref{app:experiments}), which is a failure of the controller rather than of the stack. Our experiments use a single stack and deterministic context-free tasks, some configurations learn the task in few runs, and the filter of Section \ref{sec:trained} restricts our measurements to models that follow the reference automaton. The next steps are to find training conditions under which the most likely actions of the controller stay correct beyond the training lengths, to extend the analysis to stacks whose contents are fed back into the controller and to the state of the controller, and to study the same question for other differentiable memories, such as tapes and attention.

\paragraph{Ethics Statement.} This work uses only synthetic, non-sensitive data, involves no human or animal subjects, and carries minimal dual-use or environmental risks (modest compute). We used a large language model as an assistive tool to edit the text and to check the code and reported numbers; the authors take full responsibility for all content.

\bibliography{references}
\bibliographystyle{tmlr}

\appendix

\section{Proofs}
\label{app:proofs}

\subsection{Two Anti-Concentration Inequalities from the Literature}

We use two known anti-concentration inequalities, neither of which is our result. Both bound the largest probability that a sum of independent random variables lies in a short interval, by a constant times the inverse square root of a measure of its spread. Theorem \ref{lem:kr} holds for arbitrary summands, with an absolute constant that is not explicit, and we use it to prove Theorem \ref{thm:kr-bound}. Theorem \ref{lem:bcv} concerns the special case of Bernoulli summands, with the variance as the measure of spread and the best possible constant, and we use it to prove Proposition \ref{prop:reversal}.

For a real random variable $Y$ and $h > 0$, let $Q_h(Y) \coloneqq \sup_{x \in \Real} \Prob(x \le Y \le x + h)$ be its concentration function.

\begin{citedtheorem}[Kolmogorov-Rogozin inequality, \citealp{rogozin_estimate_1961}, Theorem 1]
\label{lem:kr}
There is an absolute constant $\CKR > 0$ such that, for every $n \in \Nat$, all independent random variables $Y_1, \dots, Y_n$ and every $h > 0$,
\begin{equation*}
Q_h(Y_1 + \dots + Y_n) \le \CKR \Big( \sum_{j=1}^n \big(1 - Q_h(Y_j)\big) \Big)^{-1/2},
\end{equation*}
where the right-hand side is $+\infty$ if the sum is zero.
\end{citedtheorem}

For integer-valued random variables and $h = \frac12$, every interval $[x, x + \frac12]$ contains at most one integer, so $Q_{1/2}(Y) = \max_{k \in \Int} \Prob(Y = k)$.

\begin{citedtheorem}[\citealp{baillon2016sharp}, Theorem 1]
\label{lem:bcv}
Let $Y$ be a sum of $n$ independent Bernoulli random variables with $\Var(Y) > 0$. Then
\begin{equation*}
\sqrt{\Var(Y)}\; \Prob(Y = j) \le \eta \qquad \text{for all } j \in \Int,
\end{equation*}
where $\eta = \max_{x \ge 0} \sqrt{x}\, e^{-x} I_0(x) \approx 0.4688$ and $I_0$ is the modified Bessel function of the first kind of order $0$. The constant $\eta$ cannot be improved.
\end{citedtheorem}

\subsection{Proof of Proposition \ref{prop:equivalence}}

\propequivalence*

\begin{proof}
We use induction on $t$. For $t = 0$, $S_0[k] = \mathbf{e}_\emptyset$ and $m_k(0) = \emptyset$ for every $k$, so both sides equal $\ind\{\gamma = \emptyset\}$, which proves the base case. Now let $t \in [T]$ and assume the claim for $t - 1$. The state $m(t-1)$ is a function of $(A_s, V_s)_{s < t}$, so it is independent of $(A_t, V_t)$, since the pairs are independent. Fix $\gamma \in \Gamma \cup \{\emptyset\}$ and $k \in \{2, \dots, D-1\}$. By Definition \ref{def:discrete}, if $A_t$ is PUSH, POP or NO-OP, then $m_k(t)$ is $m_{k-1}(t-1)$, $m_{k+1}(t-1)$ or $m_k(t-1)$, respectively. Hence,

\begin{equation*}
\begin{aligned}
\Prob(m_k(t) = \gamma)
&= \sum_{c \in \mathcal{A}} a_t^c\, \Prob\big(m_k(t) = \gamma \,\big|\, A_t = c\big) \\
&= a_t^{\push}\, \Prob(m_{k-1}(t-1) = \gamma) + a_t^{\pop}\, \Prob(m_{k+1}(t-1) = \gamma) + a_t^{\noop}\, \Prob(m_k(t-1) = \gamma) \\
&= a_t^{\push}\, S_{t-1}[k-1]_\gamma + a_t^{\pop}\, S_{t-1}[k+1]_\gamma + a_t^{\noop}\, S_{t-1}[k]_\gamma \\
&= S_t[k]_\gamma.
\end{aligned}
\end{equation*}

The first equality is the law of total probability, in which terms with $a_t^c = 0$ are omitted. The second uses Definition \ref{def:discrete} and the independence of $m(t-1)$ and $A_t$, the third is the induction hypothesis, and the fourth is Definition \ref{def:differentiable}.

The depths $k = 1$ and $k = D$ differ in one term each. For $k = 1$, a PUSH puts $V_t$ on top, so $\Prob(m_1(t) = \gamma \mid A_t = \push) = \Prob(V_t = \gamma) = v_{t,\gamma}$, since $A_t$ and $V_t$ are independent. This also holds for $\gamma = \emptyset$, since $v_{t,\emptyset} = 0$ and $V_t \in \Gamma$. For $k = D$, a POP leaves depth $D$ empty, so $\Prob(m_D(t) = \gamma \mid A_t = \pop) = \ind\{\gamma = \emptyset\} = (\mathbf{e}_\emptyset)_\gamma$. The same steps then give
\begin{equation*}
\begin{aligned}
\Prob(m_1(t) = \gamma) &= a_t^{\push}\, v_{t,\gamma} + a_t^{\pop}\, S_{t-1}[2]_\gamma + a_t^{\noop}\, S_{t-1}[1]_\gamma = S_t[1]_\gamma, \\
\Prob(m_D(t) = \gamma) &= a_t^{\push}\, S_{t-1}[D-1]_\gamma + a_t^{\pop}\, (\mathbf{e}_\emptyset)_\gamma + a_t^{\noop}\, S_{t-1}[D]_\gamma = S_t[D]_\gamma,
\end{aligned}
\end{equation*}
which proves the claim for $t$.
\end{proof}

\subsection{Proof of Theorem \ref{thm:kr-bound}}

\thmkr*

\begin{proof}
In Section \ref{sec:retrieval} we showed that, given $A_{t_i} = \push$, token $t_i$ can be at the top at time $t$ only if its change in depth $Z_n$ is zero, that is, $\{\lambda(t, t_i) = 1\} \cap \{A_{t_i} = \push\} \subseteq \{Z_n = 0\}$. Since $Z_n$ is a function of $(A_s)_{s > t_i}$, which are independent of $A_{t_i}$,
\begin{equation*}
p_{t_i}(t) \le \Prob\big(Z_n = 0 \,\big|\, A_{t_i} = \push\big) = \Prob(Z_n = 0) \le \sup_{k \in \Int} \Prob(Z_n = k).
\end{equation*}
Let $q_s \coloneqq \max_{x \in \{-1,0,1\}} \Prob(X_s = x)$ and let $x_s^*$ be a value at which the maximum is attained. The variables $X_{t_i+1}, \dots, X_t$ are independent and integer-valued, so Theorem \ref{lem:kr} with $h = \frac12$ gives
\begin{equation*}
\sup_{k \in \Int} \Prob(Z_n = k) \le \CKR \Big( \sum_{s=t_i+1}^{t} (1 - q_s) \Big)^{-1/2}.
\end{equation*}
Since the variance is the smallest mean squared deviation from a constant, and $|X_s - x_s^*| \le 2$,
\begin{equation*}
\sigma_s^2 \le \E\big[(X_s - x_s^*)^2\big] \le 4\, \Prob(X_s \ne x_s^*) = 4(1 - q_s).
\end{equation*}
Summing over $s$ gives $\mathcal{V}_n \le 4 \sum_{s=t_i+1}^{t} (1 - q_s)$, and in particular the sum is positive since $\mathcal{V}_n > 0$. Hence
\begin{equation*}
\sup_{k \in \Int} \Prob(Z_n = k) \le \CKR \Big( \frac{\mathcal{V}_n}{4} \Big)^{-1/2} = \frac{2\CKR}{\sqrt{\mathcal{V}_n}}.
\end{equation*}
Finally, if $\sigma_s^2 \ge \sigma_{\min}^2$ for every $s$, then $\mathcal{V}_n \ge n \sigma_{\min}^2$, and the last claim follows.
\end{proof}

\subsection{Proof of Corollary \ref{cor:finite-weights}}

\corfinite*

\begin{proof}
Fix $t$ and an action $c$. Since every logit lies in $[-M, M]$,
\begin{equation*}
a_t^c = \frac{e^{g_t^c}}{\sum_{c'} e^{g_t^{c'}}} \ge \frac{e^{-M}}{e^{-M} + (K-1)e^{M}} = \frac{1}{1 + (K-1)e^{2M}} \eqqcolon p_M.
\end{equation*}
In particular $a_{t_i}^{\push} \ge p_M > 0$, so $p_{t_i}(t_i + n)$ is defined. Every value of $X_s$ that corresponds to at least one action has probability at least $p_M$, and the values $1$ and $-1$ both do. A value other than a most likely one therefore has probability at least $p_M$, so $1 - q_s \ge p_M$, with $q_s$ as in the proof of Theorem \ref{thm:kr-bound}. By the first two displays of that proof,
\begin{equation*}
p_{t_i}(t_i + n) \le \CKR \Big( \sum_{s=t_i+1}^{t_i+n} (1 - q_s) \Big)^{-1/2} \le \frac{\CKR}{\sqrt{np_M}} = \CKR \sqrt{\frac{1 + (K-1)e^{2M}}{n}}.
\end{equation*}
\end{proof}

\subsection{Proof of Lemma \ref{lem:ballot}}

\lemballot*

\begin{proof}
A path of $n$ unit steps from $a$ to $b$ has $(n + b - a)/2$ upward steps, so there are $\binom{n}{(n+b-a)/2}$ such paths if $n + b - a$ is even and none otherwise. By the reflection principle \citep[Chapter III.1]{feller1968introduction}, reflecting a path from $1$ to $k$ that visits $0$ in the horizontal axis up to its first visit to $0$ gives a bijection between these paths and all paths from $-1$ to $k$, each of which visits $0$ since $k \ge 1$. A path with unit steps that starts at $1$ satisfies $s_j \ge 1$ for all $j$ exactly when it never visits $0$. Hence, if $n + k - 1$ is even,
\begin{equation*}
N_{1 \to k, n} = \binom{n}{\frac{n+k-1}{2}} - \binom{n}{\frac{n+k+1}{2}},
\end{equation*}
and $N_{1 \to k, n} = 0$ otherwise. The time reversal $(s_0, \dots, s_n) \mapsto (s_n, \dots, s_0)$ maps the paths from $1$ to $k$ that stay at or above $1$ bijectively onto the paths from $k$ to $1$ that stay at or above $1$, so $N_{k \to 1, n} = N_{1 \to k, n}$.
\end{proof}

\subsection{Proof of Proposition \ref{prop:reversal}}

\propreversal*

\begin{proof}
Let $B \coloneqq \{A_{t_i} = \push\}$. The actions $A_s$, $s \neq t_i$, are independent of $B$, and there is no NO-OP, so every $X_s$ takes the values $\pm 1$.

(i) For $s \in \{t_i + 1, \dots, \tau\}$, $X_s = +1$ with probability $1-\epsilon$ and $X_s = -1$ with probability $\epsilon$. Let $w_j \coloneqq 1 + \sum_{r = t_i + 1}^{t_i + j} X_r$ for $j \in \{0, \dots, n\}$. By Section \ref{sec:retrieval}, given $B$, token $t_i$ is at depth $k$ at time $\tau$ exactly when $w_j \in [D]$ for all $j$ and $w_n = k$. Since $w_j \le 1 + j \le 1 + n \le \tau \le D$, the upper constraint always holds, so the event is $\{w_j \ge 1 \text{ for all } j\} \cap \{w_n = k\}$. A path from $1$ to $k$ with $u$ upward and $d$ downward steps has $u + d = n$ and $1 + u - d = k$, so $u = \frac{n+k-1}{2}$ and $d = \frac{n-k+1}{2}$, and it has probability $(1-\epsilon)^u \epsilon^d$. There are $N_{1 \to k, n}$ such paths that stay at or above $1$ (Lemma \ref{lem:ballot}), so $\Prob(\lambda(\tau, t_i) = k \mid B) = P_n(k)$. If $n + k - 1$ is odd, there is no such path and both sides are $0$.

(ii) For $s \in \{\tau + 1, \dots, \tout\}$, $X_s = -1$ with probability $1 - \epsilon$ and $X_s = +1$ with probability $\epsilon$, and these $n$ variables are independent of $(A_s)_{s \le \tau}$, which determine the event $\{\lambda(\tau, t_i) = k\} \cap B$. Given this event, token $t_i$ is at the top at time $\tout$ exactly when $w'_j \coloneqq k + \sum_{r=\tau+1}^{\tau+j} X_r$ satisfies $w'_j \in [D]$ for all $j \in \{0, \dots, n\}$ and $w'_n = 1$. Since $P_n(k) > 0$, $k \le n + 1$. A path from $k$ to $1$ in $n$ steps with maximum $h$ has at least $(h - k) + (h - 1)$ steps, so $h \le \frac{n+k+1}{2} \le n + 1 \le D$, and the upper constraint always holds. A path from $k$ to $1$ has $\frac{n+k-1}{2}$ downward steps, each with probability $1 - \epsilon$, and $\frac{n-k+1}{2}$ upward steps, each with probability $\epsilon$, and there are $N_{k \to 1, n} = N_{1 \to k, n}$ such paths that stay at or above $1$ (Lemma \ref{lem:ballot}). Hence the conditional probability is $P_n(k)$.

(iii) Label $t_i$ is pushed only at time $t_i$, so once token $t_i$ leaves the stack it does not return, and it can be at the top at time $\tout$ only if it is on the stack at time $\tau$. By the law of total probability over $\lambda(\tau, t_i)$, (i) and (ii),
\begin{equation*}
p_{t_i}(\tout) = \sum_{k \ge 1} \Prob\big(\lambda(\tau, t_i) = k \,\big|\, B\big)\, \Prob\big(\lambda(\tout, t_i) = 1 \,\big|\, \{\lambda(\tau, t_i) = k\} \cap B\big) = \sum_{k=1}^{n+1} P_n(k)^2,
\end{equation*}
where the terms with $P_n(k) = 0$, including all $k > n + 1$, are omitted. The events $\{\lambda(\tau, t_i) = k\}$, $k \ge 1$, are disjoint, so $\sum_{k} P_n(k) \le 1$, and
\begin{equation*}
p_{t_i}(\tout) \le \Big(\max_{k} P_n(k)\Big) \sum_{k=1}^{n+1} P_n(k) \le \max_{k} P_n(k).
\end{equation*}
Let $k \ge 1$ with $n + k - 1$ even, and $j \coloneqq \frac{n+k-1}{2} \in \{0, \dots, n\}$. By Lemma \ref{lem:ballot}, $N_{1 \to k, n} \le \binom{n}{j}$, so
\begin{equation*}
P_n(k) \le \binom{n}{j} (1-\epsilon)^{j} \epsilon^{n-j} = \Prob(Y = j), \qquad Y \sim \Binom(n, 1 - \epsilon).
\end{equation*}
The variable $Y$ is a sum of $n$ independent Bernoulli variables with $\Var(Y) = n\epsilon(1-\epsilon) > 0$, so Theorem \ref{lem:bcv} gives $\Prob(Y = j) \le \eta/\sqrt{n\epsilon(1-\epsilon)}$, which proves (iii).
\end{proof}

\subsection{Proof of Theorem \ref{thm:random-guess}}

\thmrandom*

\begin{proof}
Since $m$ and $\ell$ are generated with the same actions, $m_1(t) = V_{\ell_1(t)}$ (Section \ref{sec:derived}). Let $\mathcal{G}$ be the $\sigma$-algebra generated by $A_1, \dots, A_T$ and $(V_s)_{s \in [t] \setminus \{t_i\}}$. The index stack is a function of the actions, so the events $B \coloneqq \{A_{t_i} = \push\}$ and $\{\ell_1(t) = u\}$, for $u \in [t] \cup \{\emptyset\}$, are in $\mathcal{G}$. Only labels in $[t]$ can have been pushed by time $t$, so these events for $u \in [t] \cup \{\emptyset\}$ partition the sample space. Let
\begin{equation*}
E_1 \coloneqq \{\ell_1(t) = t_i\}, \qquad E_2 \coloneqq \{\ell_1(t) \in [t] \setminus \{t_i\}\}, \qquad E_3 \coloneqq \{\ell_1(t) = \emptyset\}.
\end{equation*}
On $E_1$, $m_1(t) = V_{t_i}$. On $E_3$, $m_1(t) = \emptyset \notin \Gamma$, so $m_1(t) \neq V_{t_i}$. On $\{\ell_1(t) = u\}$ with $u \in [t] \setminus \{t_i\}$, $m_1(t) = V_u$, which is $\mathcal{G}$-measurable. Since $V_{t_i}$ is uniform on $\Gamma$ and independent of $\mathcal{G}$ (Assumption \ref{ass:symbol}), $\Prob(V_{t_i} = V_u \mid \mathcal{G}) = \sum_{\gamma \in \Gamma} \ind\{V_u = \gamma\}\, \Prob(V_{t_i} = \gamma) = 1/|\Gamma|$. Hence, almost surely,
\begin{equation*}
\Prob\big(m_1(t) = V_{t_i} \,\big|\, \mathcal{G}\big) = \ind_{E_1} + \frac{1}{|\Gamma|}\, \ind_{E_2}.
\end{equation*}

(i) Taking the expectation over $B \in \mathcal{G}$ and dividing by $\Prob(B)$ gives
\begin{equation*}
\pi_{t_i}(t) = \Prob(E_1 \mid B) + \frac{1}{|\Gamma|}\, \Prob(E_2 \mid B).
\end{equation*}
By definition, $\Prob(E_1 \mid B) = p_{t_i}(t)$. Since $V_u \in \Gamma$ for every $u$, $E_3 = \{m_1(t) = \emptyset\}$, so $\Prob(E_3 \mid B) = e_{t_i}(t)$ and $\Prob(E_2 \mid B) = 1 - p_{t_i}(t) - e_{t_i}(t)$. Substituting,
\begin{equation*}
\pi_{t_i}(t) = p_{t_i}(t) + \frac{1 - p_{t_i}(t) - e_{t_i}(t)}{|\Gamma|} = \frac{1}{|\Gamma|} + \Big(1 - \frac{1}{|\Gamma|}\Big) p_{t_i}(t) - \frac{e_{t_i}(t)}{|\Gamma|}.
\end{equation*}

(ii) On $B^c$ the label $t_i$ is never pushed, so $E_1 \cap B^c = \emptyset$ and
\begin{equation*}
\Prob\big(\{m_1(t) = V_{t_i}\} \cap B^c\big) = \frac{1}{|\Gamma|}\, \Prob(E_2 \cap B^c) \le \frac{\Prob(B^c)}{|\Gamma|}.
\end{equation*}
By (i) and $e_{t_i}(t) \ge 0$, $\Prob(\{m_1(t) = V_{t_i}\} \cap B) = \Prob(B)\, \pi_{t_i}(t) \le \Prob(B) \big(\frac{1}{|\Gamma|} + (1 - \frac{1}{|\Gamma|}) p_{t_i}(t)\big)$. Adding the two bounds gives (ii).

If the actions are independent, the proof of Theorem \ref{thm:kr-bound}, which only uses the actions, gives $p_{t_i}(t) \le 2\CKR/\sqrt{\mathcal{V}_n}$. The last claim follows from (i) with $e_{t_i}(t) \ge 0$, and from (ii) with $\Prob(B) \le 1$.
\end{proof}

\subsection{Proof of Corollary \ref{cor:output}}

\coroutput*

\begin{proof}
Let $\mathcal{G}$ be the $\sigma$-algebra generated by $A_1, \dots, A_{2\tau}$, $(V_s)_{s \in [\tout] \setminus \{t_i\}}$ and $G$. Since $V_{t_i}$ is independent of $A_1, \dots, A_{2\tau}$ and $(V_s)_{s \in [\tout] \setminus \{t_i\}}$ (Assumption \ref{ass:symbol}), and $G$ is independent of all of these and of $V_{t_i}$, the value $V_{t_i} = \xi_{t_i}$ is independent of $\mathcal{G}$. Let $F \coloneqq \{A_{\tout+1} = \pop\}$, which is defined since $\tout + 1 = \tau + n + 1 \le 2\tau$, and let $E_1, E_2, E_3$ be as in the proof of Theorem \ref{thm:random-guess} with $t = \tout$. On $E_1 \cap F$, $O = V_{t_i}$. On $E_2 \cap F$, $O = V_{\ell_1(\tout)}$ with $\ell_1(\tout) \neq t_i$, and otherwise $O = G$. In the last two cases $O$ is $\mathcal{G}$-measurable, so, as in the proof of Theorem \ref{thm:random-guess},
\begin{equation*}
\Prob\big(O = V_{t_i} \,\big|\, \mathcal{G}\big) = \ind_{E_1 \cap F} + \frac{1}{|\Gamma|}\big(1 - \ind_{E_1 \cap F}\big).
\end{equation*}
Taking expectations gives $\Prob(O = \xi_{t_i}) = \frac{1}{|\Gamma|} + (1 - \frac{1}{|\Gamma|})\, \Prob(E_1 \cap F)$. The event $E_1$ is contained in $B = \{A_{t_i} = \push\}$ and determined by $A_1, \dots, A_{\tout}$, which are independent of $A_{\tout + 1}$. Hence
\begin{equation*}
\Prob(E_1 \cap F) = \Prob(F)\, \Prob(B)\, \Prob(E_1 \mid B) = (1 - \epsilon)(1 - \epsilon)\, p_{t_i}(\tout). \qedhere
\end{equation*}
\end{proof}

\paragraph{The top of the stack in Figure \ref{fig:theory-vs-empirical}.}
If the output is the symbol at the top of the stack, as in Theorem \ref{thm:random-guess}(i), rather than the output rule of Corollary \ref{cor:output}, an empty stack gives a wrong output rather than a guess. In the setting of Figure \ref{fig:theory-vs-empirical}, the probability that the top is empty at time $\tout$ is below $10^{-8}$ for $n \le 50$, but $0.14$ for $n = 90$ and $0.42$ for $n = 99$, and the symbol match probability $\pi_{t_i}(\tout)$ falls below $1/|\Gamma|$ for every $n \ge 88$, which by Theorem \ref{thm:random-guess}(i) can only happen because the stack may be empty.

\section{Experimental Details and Further Results}
\label{app:experiments}

\paragraph{Input distributions.}
In sequence reversal, each training batch draws an upper bound $M$ uniformly from $\{10, \dots, 60\}$, and each input of the batch has a length drawn uniformly from $\{1, \dots, M\}$, with independent uniform bits. In Dyck-2, each batch draws a prefix length uniformly from $\{10, \dots, 60\}$. The prefix opens a bracket with probability $1/2$ and otherwise closes the most recent unclosed bracket, except that it always opens when no bracket is unclosed and always closes when $D - 10 = 290$ brackets are unclosed, and each opened bracket has either type with probability $1/2$. In stack manipulation, each batch draws a length $\ell$ uniformly from $\{10, \dots, 60\}$. Each input has an initial stack of length $k$ drawn uniformly from $\{1, \dots, \ell - 1\}$, with uniform bits, followed by $\ell - k$ instructions drawn uniformly from $\{\text{POP}, \text{PUSH } 0, \text{PUSH } 1\}$, as in \citet{deletang2023neural}. During training the correct output is fed back, and the loss is the cross-entropy of the predictions from EQ up to and including EOS. The evaluation inputs of length $L$ come from the same generators with this length. The stack depth is $D = 600$ in training for sequence reversal and stack manipulation, and $D = \max(600, L+2)$ at evaluation. For Dyck-2, $D = 300$ throughout, and since a prefix never has more than $290$ unclosed brackets, the stack never overflows.

\paragraph{Controllers.}
The affine controller has a state $\mathbf{q}_t \in \Delta^{|Q|-1}$, the output of a softmax over $|Q|$ units with a fixed initial vector $\mathbf{q}_0 \in [0,1]^{|Q|}$, and $f_q$, $f_a$ and $f_o$ are learned affine functions of
\begin{equation*}
\begin{bmatrix} W_{\mathrm{stack}}\, \mathbf{r}_t + \mathbf{b}_{\mathrm{stack}} \\ E\, \mathbf{x}_t \\ W_{\mathrm{state}}\, \mathbf{q}_{t-1} + \mathbf{b}_{\mathrm{state}} \end{bmatrix} \in \Real^{3d},
\end{equation*}
followed by a softmax for $f_q$, with $d = 64$, $|Q| = 2$ for sequence reversal and stack manipulation, and $|Q| = 1$ for Dyck-2. With $|Q| = 1$ the state is constant from $t = 1$ on, so from then on the actions and outputs depend only on the current input and the top of the stack. The MLP controllers compute
\begin{equation*}
\mathbf{h}_t^{(1)} = \operatorname{ReLU}\big(W_1 [E\mathbf{x}_t; \mathbf{r}_t; \mathbf{q}_{t-1}] + \mathbf{b}_1\big), \qquad \mathbf{h}_t^{(j)} = \operatorname{ReLU}\big(W_j \mathbf{h}_t^{(j-1)} + \mathbf{b}_j\big), \quad j \in \{2, \dots, J\},
\end{equation*}
with an embedding and hidden layers of width $d$, and the action logits, the output logits and $\mathbf{q}_t = \tanh(W_q \mathbf{h}_t^{(J)} + \mathbf{b}_q) \in [-1,1]^{d}$ are affine functions of $\mathbf{h}_t^{(J)}$, with $\mathbf{q}_0 = \mathbf{0}$. The MLP has $J = 1$ and the deep MLP $J = 5$, both with $d = 64$. In all of these controllers $\mathbf{x}_t$ is one-hot, $\mathbf{r}_t \in \Delta^{|\Gamma|}$ and $\mathbf{q}_{t-1}$ lies in a bounded set, so for fixed weights the action logits are bounded uniformly over inputs and times. Table \ref{tab:params} gives the number of parameters.

\paragraph{Training and checkpoints.}
We train with Adam, with learning rate $10^{-4}$ and batch size $64$. The seed of a run fixes the initialisation and the training data. Every $100$ steps we compute the validation loss, the cross-entropy averaged over the output tokens of a fixed set of $1024$ inputs from the training distribution, the same for all runs of a task. The parameters are saved the first time the validation loss falls below each level, and training stops once all levels are reached, or after $30{,}000$ steps ($60{,}000$ for the deep MLP). Besides the three levels used in the figures, the runs also save the parameters at $3 \cdot 10^{-2}$ and $3 \cdot 10^{-3}$, and, except for the deep MLP, at $10^{-4}$. Table \ref{tab:seeds} gives the number of runs that reach each level.

\paragraph{Reference actions and filter.}
In sequence reversal, the reference pushes every input bit. In Dyck-2 it pushes every open bracket and pops on every closing bracket, and in stack manipulation it pushes every bit of the initial stack and of a PUSH instruction, and pops on a POP instruction when its stack is not empty. In all three tasks it pops once at every step from EQ on while its stack is not empty, so the prediction at the step at which it pops a token is the symbol of that token. Let $d_s \in \{+1, 0, -1\}$ be the depth change of the largest of $a_s^{\push}$, $a_s^{\noop}$ and $a_s^{\pop}$, and $d^*_s$ that of the reference action. A token pushed at time $t_i$ and popped by the reference at time $t+1$ passes the filter if $d_{t_i} = +1$, $d_{t+1} = -1$ and $d_s = d^*_s$ for $t_i < s \le t$. The filter keeps $71\%$, $73\%$ and $85\%$ of the output tokens of the affine controller, the MLP and the deep MLP.

\begin{table}[ht]
    \centering
    \begin{tabular}{lrrr}
        & Affine & MLP & Deep MLP \\
        \hline
        Sequence reversal & $2{,}891$ & $13{,}513$ & $30{,}153$ \\
        Dyck-2 & $3{,}148$ & $13{,}771$ & $30{,}411$ \\
        Stack manipulation & $3{,}662$ & $13{,}900$ & $30{,}540$ \\
    \end{tabular}
    \caption{Number of parameters of each controller, including the input embedding.}
    \label{tab:params}
\end{table}

\begin{table}[ht]
    \centering
    \begin{tabular}{lccc}
        & Affine & MLP & Deep MLP \\
        \hline
        Sequence reversal & $3/3/2$ $(2/2/1)$ & $4/4/3$ $(3/3/2)$ & $5/5/5$ $(5/5/5)$ \\
        Dyck-2 & $10/10/10$ $(10/10/10)$ & $3/3/3$ $(3/3/3)$ & $4/3/3$ $(2/2/2)$ \\
        Stack manipulation & $1/1/1$ $(1/1/1)$ & $4/4/3$ $(2/2/2)$ & $3/3/3$ $(2/3/3)$ \\
    \end{tabular}
    \caption{Number of runs, out of ten, that reach validation loss $10^{-1}$, $10^{-2}$ and $10^{-3}$. In brackets, the number of these runs in which more than half of the output tokens pass the filter of Section \ref{sec:trained} under free-running decoding.}
    \label{tab:seeds}
\end{table}

\paragraph{Input lengths.}
For each checkpoint we run $10$ inputs of a probe length $L_0$ with the correct output fed back ($L_0 = 100$, and $L_0 = 200$ for Dyck-2), and estimate the growth rate $c$ as the mean over these inputs of the largest $\mathcal{V}_n$ of the input, divided by $L_0$. We set $L_{\max} = 10/c$, rounded to two significant figures and restricted to $[20, 4000]$ ($[20, 16000]$ for Dyck-2), and evaluate at the lengths $L_{\max}/4$, $L_{\max}/2$ and $L_{\max}$, each rounded to two significant figures. At each length we use enough inputs for about $3{,}000$ output tokens, between $10$ and $200$. The inputs at each length are generated from a fixed seed, so checkpoints of a task that are evaluated at the same length see the same inputs. For the controllers of Figure \ref{fig:accuracy-grid}, the lengths used are $28$ to $4{,}000$ for sequence reversal, $48$ to $5{,}900$ for Dyck-2 and $34$ to $4{,}000$ for stack manipulation. For Dyck-2, the largest $\mathcal{V}_n$ varies strongly between inputs of the same length, since the bottom token of the final stack is pushed after the last time the prefix is balanced, so the largest $\mathcal{V}_n$ over all inputs of a checkpoint is between $20$ and $30$ for the controllers of Figure \ref{fig:accuracy-grid}.

\paragraph{Binning.} In Figure \ref{fig:accuracy-grid} and the figures of this appendix, the output tokens of each run that pass the filter, from all input lengths, are binned by $\mathcal{V}_n$ (width $0.5$ up to $8$, then $[8,9)$, $[9,10)$ and $[10,12)$), and bins with fewer than $10$ tokens are dropped. Each curve is the mean of the per-run values over the runs with at least $10$ tokens in the bin, and a bin is shown only if at least two runs contribute to it (or one, when only one run has tokens that pass the filter).  \paragraph{Computing $\mathcal{V}_n$ and $p_{t_i}(t)$.}
For a token pushed at time $t_i$ and popped by the reference at time $t+1$, $\mathcal{V}_n = \sum_{s=t_i+1}^{t} \sigma_s^2$ with $\sigma_s^2 = (a_s^{\push} + a_s^{\pop}) - (a_s^{\push} - a_s^{\pop})^2$, where $a_s^{\push} = \sum_{\gamma \in \Gamma} a_s^{\push_\gamma}$, computed from the action distributions of the run. For the retrieval probability, let $M_{t_i}(k) = \ind\{k = 1\}$ and, for $s \in \{t_i + 1, \dots, t\}$ and $k \ge 1$,
\begin{equation*}
M_s(k) = a_s^{\noop} M_{s-1}(k) + a_s^{\push} M_{s-1}(k-1) + a_s^{\pop} M_{s-1}(k+1), \qquad M_{s-1}(0) \coloneqq 0.
\end{equation*}
By Section \ref{sec:retrieval}, $M_s(k) = \Prob(\lambda(s, t_i) = k \mid A_{t_i} = \push)$ for an unbounded stack: the depth of the token moves by $X_s$, and the mass $a_s^{\pop} M_{s-1}(1)$ that is popped from depth $1$ leaves the stack. Hence $p_{t_i}(t) = M_t(1)$. To compute this for all tokens of long inputs, we run the same recursion in the displacement $\lambda(s, t_i) - \lambda^*(s)$ from the depth $\lambda^*(s)$ of the token under the reference actions, restricted to displacements of absolute value at most $30$. On recorded inputs, this agrees with the full recursion to $5 \cdot 10^{-7}$. The recursion treats the stack as unbounded. A token can leave a stack of depth $D$ at the bottom only if it is pushed at least $D - \lambda^*(s) + 1$ positions deeper than under the reference, which for our depths concerns only the first tokens of the longest inputs of sequence reversal and stack manipulation.

\begin{figure}[ht]
    \centering
    \includegraphics[width=0.9\linewidth]{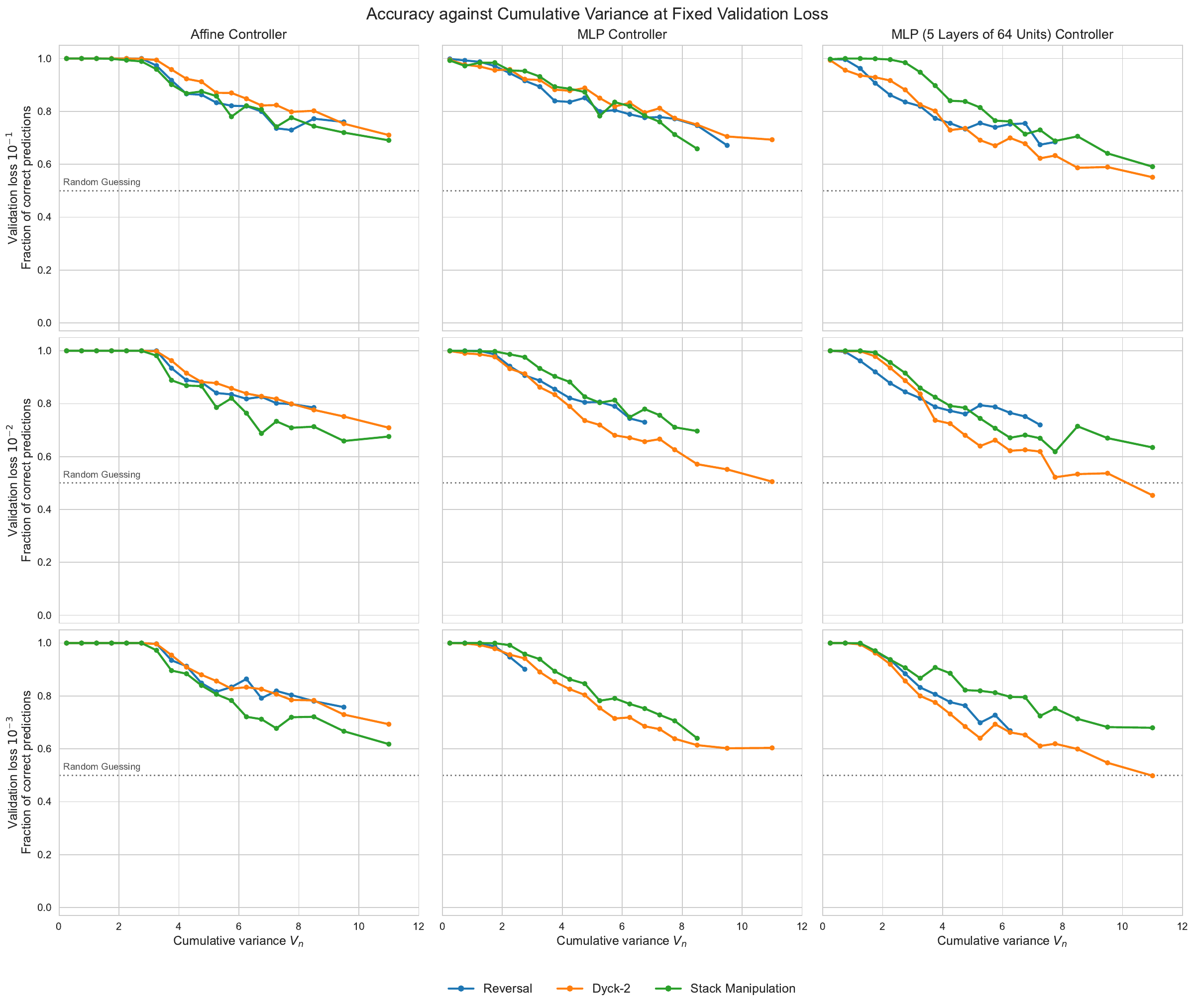}
    \caption{As Figure \ref{fig:accuracy-grid}, with the correct output fed back instead of free-running decoding.}
    \label{fig:grid-teacher-forced}
\end{figure}

\paragraph{Free-running and teacher-forced decoding.}
The figures of Section \ref{sec:trained} use free-running decoding. For the target tokens after an early EOS, which count as wrong, we compute $\mathcal{V}_n$ and the filter from a run that continues decoding in the same way after the EOS. Figure \ref{fig:grid-teacher-forced} shows the same checkpoints and inputs with the correct output fed back, as in training. The two runs receive the same inputs up to the first wrong prediction, so they agree up to and including it, and the whole output is correct in one exactly when it is correct in the other. After a wrong prediction, free-running decoding feeds the wrong token back. For the affine controllers this has almost no effect: on the tokens that pass the filter in both runs, the two agree on whether the prediction is correct for at least $99.6\%$ of the tokens of every task and validation loss, and the curves differ by at most $0.023$. For the MLP controllers they agree on $86\%$ to $97\%$ (MLP) and $74\%$ to $98\%$ (deep MLP) of the tokens, and the curves differ by up to $0.22$ and $0.34$, the free-running ones being mostly lower.

Most of this difference on Dyck-2 and stack manipulation comes from an early EOS, which ends the output, after which every target token counts as wrong. Pooled over runs and validation losses, the tokens after an early EOS make up $49\%$ (MLP) and $70\%$ (deep MLP) of the wrong predictions on Dyck-2, and $87\%$ of those of the deep MLP on stack manipulation, against $9\%$ and $2\%$ for the affine controller. For the affine controller and the MLP, the top of the differentiable stack puts a median mass of $0.45$ to $0.59$ on the empty symbol at the step of the early EOS, against a median below $10^{-3}$ at correct predictions, for each controller and task. These controllers end the output when the top of the stack is partly empty, which is the situation in which, by Theorem \ref{thm:random-guess}(i), the symbol match probability can fall below random guessing. For the deep MLP, the empty mass at the early EOS is below $10^{-3}$ in at least a quarter (Dyck-2) and half (stack manipulation) of the inputs, so this controller also ends the output while the stack still holds tokens.

\begin{figure}[ht]
    \centering
    \includegraphics[width=0.9\linewidth]{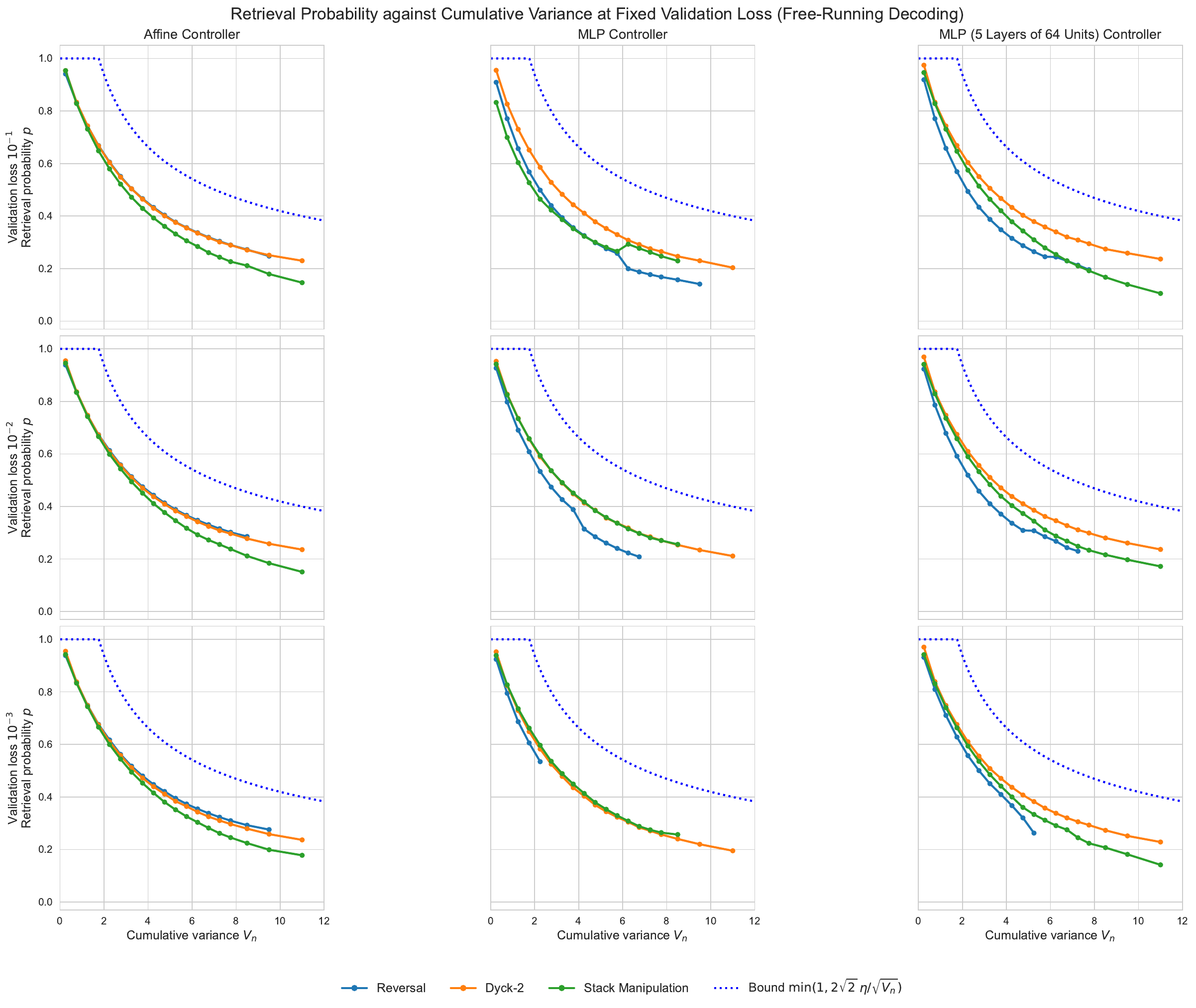}
    \caption{Mean retrieval probability $p_{t_i}(t)$ against $\mathcal{V}_n$, binned as in Figure \ref{fig:accuracy-grid}, for the tokens of Figure \ref{fig:accuracy-grid} with $\mathcal{V}_n \le 12$. Dotted: $\min(1, 2\sqrt{2}\,\eta/\sqrt{\mathcal{V}_n})$, the bound of Proposition \ref{prop:reversal}(iii) written in terms of $\mathcal{V}_n$.}
    \label{fig:retrieval-grid}
\end{figure}

\begin{figure}[ht]
    \centering
    \includegraphics[width=0.9\linewidth]{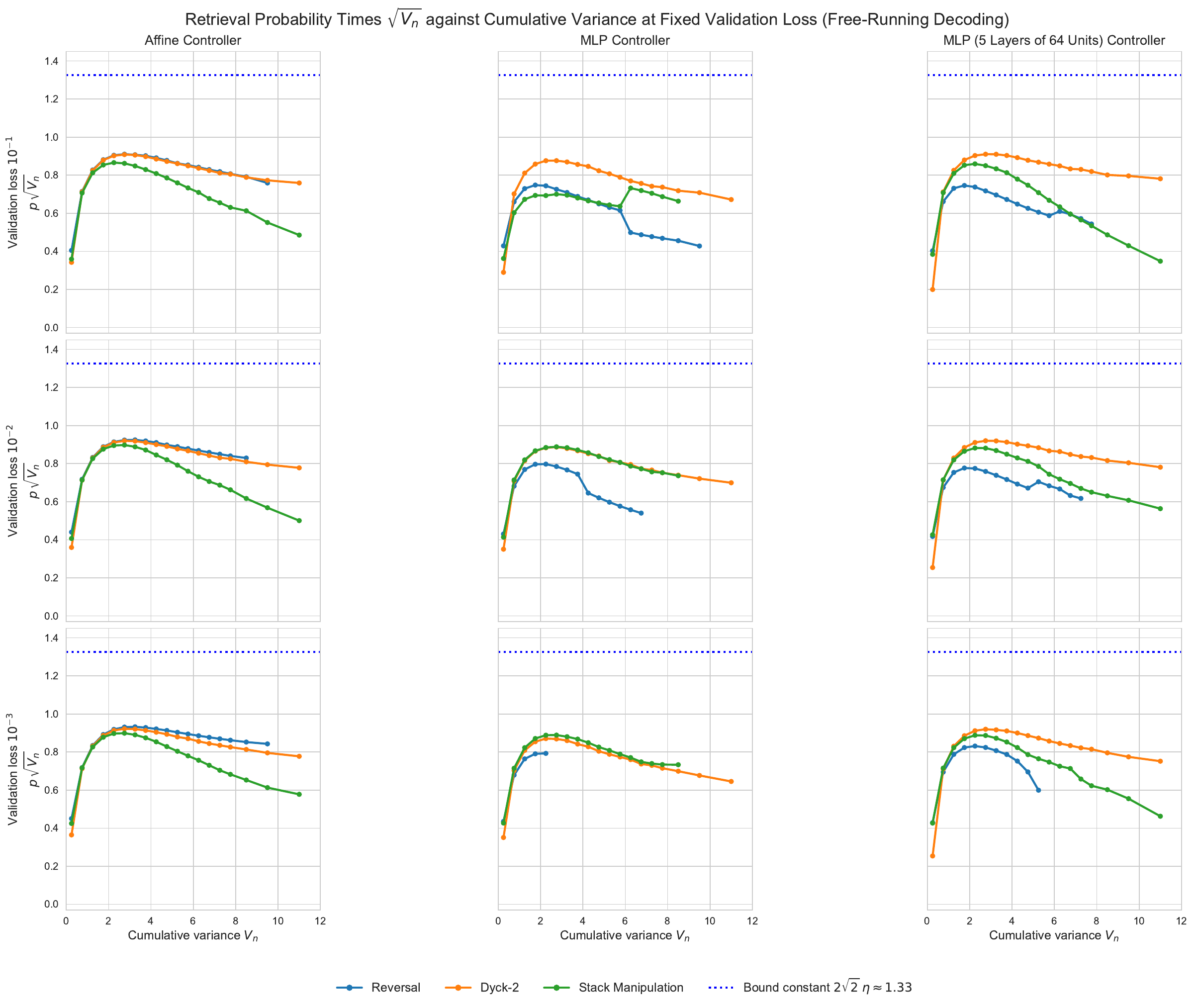}
    \caption{Mean of $p_{t_i}(t)\sqrt{\mathcal{V}_n}$ against $\mathcal{V}_n$, as in Figure \ref{fig:retrieval-grid}. Dotted: the constant $2\sqrt{2}\,\eta \approx 1.33$.}
    \label{fig:retrieval-scaled-grid}
\end{figure}

\paragraph{Retrieval probability.}
Figures \ref{fig:retrieval-grid} and \ref{fig:retrieval-scaled-grid} show the retrieval probability $p_{t_i}(t)$ and $p_{t_i}(t)\sqrt{\mathcal{V}_n}$ against $\mathcal{V}_n$, for the tokens of Figure \ref{fig:accuracy-grid} with $\mathcal{V}_n \le 12$. In the constant-error model, Proposition \ref{prop:reversal}(iii) and $\mathcal{V}_{2n} = 8n\epsilon(1-\epsilon)$ give $p_{t_i}(\tout) \le 2\sqrt{2}\,\eta / \sqrt{\mathcal{V}_{2n}} \approx 1.33/\sqrt{\mathcal{V}_{2n}}$. The trained models do not satisfy Assumption \ref{ass:constant}, and Theorem \ref{thm:kr-bound} only gives the bound $2\CKR/\sqrt{\mathcal{V}_n}$, whose constant is not explicit. Nevertheless, over all $1.1$ million tokens of the four controllers, the largest value of $p_{t_i}(t)\sqrt{\mathcal{V}_n}$ is $0.936$, so every token satisfies $p_{t_i}(t) \le 0.94/\sqrt{\mathcal{V}_n}$. For comparison, the largest value of $p_{t_i}(\tout)\sqrt{\mathcal{V}_{2n}}$ in the constant-error model with $\epsilon = 0.004$ and $\mathcal{V}_{2n} \le 12$ is $0.93$. For the affine controllers, the mean of $p_{t_i}(t)\sqrt{\mathcal{V}_n}$ in a bin is at most $0.93$, and for the MLP controllers at most $0.92$, with their lowest values on sequence reversal.

\paragraph{Further results for Section \ref{sec:trained}.} The checkpoint of Figure \ref{fig:stack-illustration} puts a median of $1.6\%$ of the probability on wrong actions per step, and every token with $\mathcal{V}_n < 3.5$ on its inputs is output correctly. For the affine controller, the smallest $\mathcal{V}_n$ of a wrong prediction is at least $2.6$ in every checkpoint except one, where it is $1.7$, and only $0.02\%$ of the tokens with $p_{t_i}(t) \ge 1/2$ are predicted wrongly. On Dyck-2, the growth rate $c$ of the largest $\mathcal{V}_n$ of an input (median over runs) is $0.017$ per input token at validation loss $10^{-1}$, $0.0054$ at $10^{-2}$ and $0.0026$ at $10^{-3}$. The median $\mathcal{V}_n$ of the affine tokens with $p_{t_i}(t) \in [0.48, 0.52]$ is $3.40$ for sequence reversal, $3.35$ for Dyck-2 and $3.12$ for stack manipulation. In the constant-error model, the exact value of Proposition \ref{prop:reversal}(iii) first falls below $1/2$ at $\mathcal{V}_{2n} = 3.42$ to $3.48$ for $\epsilon \in \{0.004, 0.01, 0.02, 0.05\}$. For the MLP controllers the same median is $3.1$ to $3.4$ on Dyck-2 and stack manipulation, and $2.8$ (MLP) and $2.5$ (deep MLP) on sequence reversal. Their curves fall below $0.9$ at $\mathcal{V}_n$ between $1.5$ and $4$, against $3.5$ to $5.5$ for the affine controller.

\end{document}